\documentclass[letterpaper,journal]{IEEEtran}
\usepackage{amsmath,amsfonts}
\usepackage{algorithmic}
\usepackage{algorithm}
\usepackage{array}
\usepackage{textcomp}
\usepackage{stfloats}
\usepackage{url}
\usepackage{verbatim}
\usepackage{graphicx}
\usepackage{cite}
\usepackage{xcolor}
\usepackage{colortbl}
\usepackage{booktabs}

\usepackage{pifont}

\begin{document}
\bstctlcite{IEEEexample:BSTcontrol}

\title{IntrinsicGrid: Fast Material-Aware 3D Intrinsic Decomposition and Editing on Sparse Voxel Grids}

\author{Zihang Zhang and Fumihiko Ino
	\thanks{This work has been submitted to the IEEE for possible publication. Copyright may be transferred without notice, after which this version may no longer be accessible.}%
	\thanks{This work was supported by JSPS KAKENHI Grant Number JP23K28061 and JST BOOST, Japan Grant Number JPMJBS2402.
		(\textit{Corresponding author: Zihang Zhang.})}%
	\thanks{Zihang Zhang and Fumihiko Ino are with the Graduate School of
		Information Science and Technology, The University of Osaka, Suita, Osaka 565-0871, Japan (e-mail:
		zh-zhang@ist.osaka-u.ac.jp; ino@ist.osaka-u.ac.jp).}%
}

\maketitle

\begin{abstract}
	3D intrinsic decomposition separates a scene into reflectance and shading from posed multi-view images for view-consistent editing,
	but the images constrain only the product of the two components.
	Existing methods address this ambiguity with 2D pixel priors that can cross surface boundaries or with pretrained albedo predictors whose outputs change across views. 
	Both choices limit 3D decomposition accuracy.
	Moreover, neural fields take hours to optimize per scene, and global cluster edits modify every surface in that cluster.
	We present \textit{IntrinsicGrid},
	which stores and optimizes density, RGB reflectance, scalar shading, and a view-dependent residual on a sparse voxel grid from RGB images alone without a neural network.
	On this 3D grid, local priors compare neighboring surface voxels using the colors observed across all training views for an initial decomposition.
	Because local priors leave separated surfaces and inter-material brightness unaligned,
	a kernel density estimate groups voxels of similar reflectance into materials,
	and grid connectivity divides each material into regions.
	Alignment pulls each material toward one reflectance,
	and calibration sets the relative brightness across materials from boundary shading continuity.
	On the NeRF-Synthetic and Synthetic4Relight datasets, IntrinsicGrid achieves the highest reflectance peak signal-to-noise ratio without ground-truth scale correction,
	and stays highest on NeRF-Synthetic under a shared brightness rule.
	Across three datasets, IntrinsicGrid trains in 3.7 to 8.9 minutes on average, 28 to 83 times faster than IntrinsicNeRF.
	Once trained, the grid supports direct edits of reflectance, shading, and density per voxel, region, or material without retraining.
\end{abstract}

\begin{figure}[!t]
	\centering
	\includegraphics[width=\linewidth]{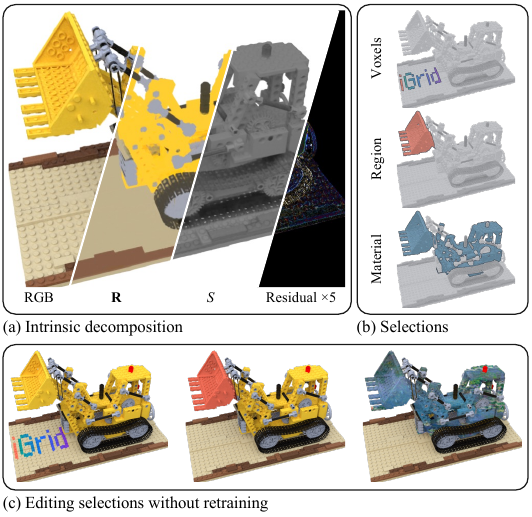}
	\caption{IntrinsicGrid decomposes a scene into reflectance, shading, and residual on a sparse voxel grid.
		(a) Decomposition of one rendered view. (b) Selected voxels, a connected region, and a material.
		(c) Edits of these selections without retraining.}
	\label{fig:teaser}
\end{figure}

\section{Introduction}
\label{sec:introduction}
\IEEEPARstart{I}{ntrinsic} decomposition separates scene appearance into reflectance and shading.
Reflectance describes the surface color, and shading captures the effects of geometry and illumination.
Separating them lets users recolor surfaces under the captured lighting, or adjust lighting without changing surface color (Fig.~\ref{fig:teaser}).
These edits allow creators to reuse captured objects in multimedia content, such as product color variants or game assets lit by a game engine.
Intrinsic image decomposition operates on a single image,
whereas 3D intrinsic decomposition estimates both components from posed multi-view images as 3D scene attributes~\cite{intrinsicnerf,intrinsicgs,intrinsic3dgs},
so edits stay consistent across views.
However, multiple views constrain geometry, not the decomposition.
Under fixed illumination, a shadowed surface stays dark in every view,
and assigning this darkness to reflectance violates neither the images nor multi-view consistency.

\begin{figure}[!t]
	\centering
	\includegraphics[width=\linewidth]{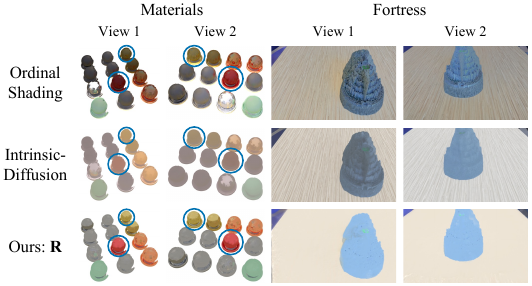}
	\caption{Two test views of Materials from NeRF-Synthetic~\cite{nerf} and Fortress from LLFF~\cite{llff}.
		Albedo of Ordinal Shading~\cite{careaga2023ordinal} and IntrinsicDiffusion~\cite{intrinsicdiffusion} varies across views (circled spheres), but our raw reflectance does not.}
	\label{fig:consistency}
\end{figure}

Existing 3D methods therefore obtain priors either from the captured images alone or from albedo predicted by pretrained models.
In the first group, IntrinsicNeRF and Intrinsic-GS apply smoothness and reflectance priors between rendered pixels,
and cluster reflectance globally to link separated parts of a material~\cite{intrinsicnerf,intrinsicgs}.
These priors act in 2D image space,
where neighboring pixels may belong to different 3D surfaces.
In addition, editing a global cluster in IntrinsicNeRF recolors every surface in that cluster,
and training its neural network takes several hours per scene.
In the second group, Lanvin \textit{et al.} and Intrinsic PAPR guide 3D optimization with albedo predicted from video segments or single views~\cite{intrinsic3dgs,intrinsicpapr}.
However, a single view determines neither the albedo scale nor whether a dark area is a shadow~\cite{intrinsicpapr,mvid},
so the predicted albedo of one surface can change across views (Fig.~\ref{fig:consistency}).
These inconsistent predictions must be reconciled into one 3D reflectance field,
and the result depends on how well the predictor generalizes to the captured scene~\cite{wei2026intrinsicreal}.

We follow the first group and use no pretrained albedo predictor.
Our proposed IntrinsicGrid (Fig.~\ref{fig:teaser}) builds on the sparse voxel grid of Plenoxels~\cite{plenoxels},
which uses no neural network and optimizes in minutes.
Each voxel stores density, RGB reflectance, scalar shading, and a view-dependent residual for effects such as highlights.
Shading is a scalar under the gray-shading assumption~\cite{liveintrinsic},
which states that lighting changes the color intensity but not its chromaticity.
On this regular 3D grid, priors compare each surface voxel with its fixed 3D neighbors instead of rendered pixels that may lie on different surfaces.

Optimizing these voxel attributes from RGB images alone leaves three ambiguities, which our training stages address in turn.
(i) The RGB loss constrains only the product of reflectance and shading at each voxel.
Our prefix stage caches the colors observed at each surface voxel across all training views.
Local priors then encourage neighboring voxels with similar observed chromaticity to share reflectance and 
assign intensity-only changes to shading.
(ii) Local priors between neighboring voxels cannot link separated parts of the same surface color,
so a shadowed part can converge to a darker reflectance.
Therefore, we compute a kernel density estimate (KDE) of surface-voxel reflectance to group voxels of similar reflectance into materials at its peaks,
and use voxel connectivity to divide each material into connected regions.
Alignment then pulls each material toward one reflectance,
bringing its lit and shadowed parts to the same color.
(iii) The relative brightness between materials remains free,
because scaling the reflectance of a whole material by a factor and its shading by the inverse renders the same colors.
Calibration sets these factors by assuming shading continuity across material boundaries~\cite{garces2012clustering}.
Our contributions are as follows.
\begin{itemize}
	\item We represent 3D intrinsic decomposition on a sparse voxel grid storing RGB reflectance, scalar shading, and a view-dependent residual per voxel,
		  optimized in minutes from RGB images with multi-view observed-color priors.
	\item We group surface voxels into nested materials via a reflectance KDE to guide alignment and calibration, 
		  and divide each material into connected 3D regions.
	\item We enable direct edits of reflectance, shading, and density on single voxels, regions, or entire materials without retraining,
		  including local artifact correction.
\end{itemize}

This article extends our conference paper~\cite{intrinsicgrid_icassp}, which used view-dependent shading, a view-independent residual, and single-ray chromaticity priors.
Here, we replace that design with scalar shading, a view-dependent residual, and multi-view observed-color priors,
and add KDE-based materials and regions, alignment, and brightness calibration.
Custom CUDA kernels reduce training from hours to minutes (Section~\ref{subsec:ablations}),
and editing expands from global adjustments to single voxels, regions, and materials.
We also expand the evaluation from one dataset and one intrinsic baseline to three datasets and eight baselines,
and release our code, models, and datasets at \url{https://www.zihangzh.com/igrid}.

\section{Related Work}
\label{sec:related_work}
\textit{Intrinsic image decomposition.}
Single-image methods rely on hand-crafted priors or learned predictors.
Optimization-based methods constrain the relationships between pixels.
A large chromaticity change between neighboring pixels indicates a reflectance edge,
whereas an intensity-only change is assigned to shading~\cite{shen2008intrinsic,liveintrinsic}.
Non-local priors further connect distant pixels of similar color~\cite{bell2014intrinsic,liveintrinsic},
and Garces \textit{et al.} group pixels and set their relative brightness from shading continuity across their boundaries~\cite{garces2012clustering}.
Learning-based methods such as Ordinal Shading~\cite{careaga2023ordinal}, Colorful Diffuse~\cite{colorfulshading},
and IntrinsicDiffusion~\cite{intrinsicdiffusion} instead predict albedo from each image.
MVID processes several views jointly but still outputs one albedo image per view~\cite{mvid}.
Trained mainly on synthetic data,
such predictors often need adaptation to real images~\cite{wei2026intrinsicreal}.
IntrinsicGrid brings local chromaticity cues, non-local color grouping,
and boundary shading continuity onto a 3D voxel grid constrained jointly by all views.

\textit{Inverse rendering and 3D intrinsic decomposition.}
Physically based inverse rendering recovers geometry, bidirectional reflectance distribution function (BRDF) parameters, 
and explicit lighting such as environment maps~\cite{nerfactor,invrender,tensoir,gsir}. 
UniVoxel stores these quantities in voxels to speed up training~\cite{univoxel}.
Unlike inverse rendering,
3D intrinsic decomposition separates scene color into reflectance and captured shading for editing without an explicit lighting model.
One line of work fits 3D scenes to pretrained predictors.
Lanvin \textit{et al.} fit intrinsic Gaussians to video albedo from DiffusionRenderer~\cite{diffusionrenderer} on overlapping segments~\cite{intrinsic3dgs},
and Intrinsic PAPR fuses single-view albedo hypotheses with space carving~\cite{intrinsicpapr}.

Another line optimizes from RGB images alone.
IntrinsicNeRF combines pixel-level priors with adaptive mean-shift clustering,
pulling reflectance toward cluster centers that serve as editing units~\cite{intrinsicnerf}.
Intrinsic-GS adapts this design to 3D Gaussians using K-means with a predefined cluster count~\cite{intrinsicgs},
whereas our conference version applies only local priors on a sparse voxel grid without clustering~\cite{intrinsicgrid_icassp}.
IntrinsicGrid also groups reflectance around distribution peaks, 
but estimates a per-feature KDE on stored surface voxels rather than single-bandwidth mean shift on rendered pixels.
It further builds nested materials to guide a separate alignment stage and boundary calibration, 
and divides them into connected regions. 

\textit{Explicit representations and editing.}
Fast radiance fields store scene parameters in spatial data structures to reduce or avoid neural network evaluations~\cite{muller2022instant,chen2025atmnerf,kerbl20233d}.
Plenoxels optimizes density and spherical-harmonic colors on a sparse voxel grid with custom CUDA kernels~\cite{plenoxels}
and prunes empty or invisible voxels~\cite{plenoxels,freitas2026visibility}.
IntrinsicGrid replaces the color coefficients of Plenoxels with intrinsic attributes.
Unlike Gaussian primitives, which move during optimization, voxels keep fixed 3D neighbors, and IntrinsicGrid uses them for both local priors and connected-region selection.
Without spatial regions, PaletteNeRF recolors a scene through a small color palette~\cite{kuang2023palettenerf}.
As in 2D palette recoloring~\cite{zhang2022blind}, changing a palette color affects every surface sharing that color unless an external segmentation restricts it.
Alternatively, Lanvin \textit{et al.} paint one view of a planar surface and re-optimize the scene~\cite{intrinsic3dgs},
while TrAME edits 3D Gaussians from text prompts~\cite{luo2025trame}.
IntrinsicGrid instead edits the stored attributes of selected voxels, regions, or materials without re-optimization.

\begin{figure*}[!t]
	\centering
	\includegraphics[width=\textwidth]{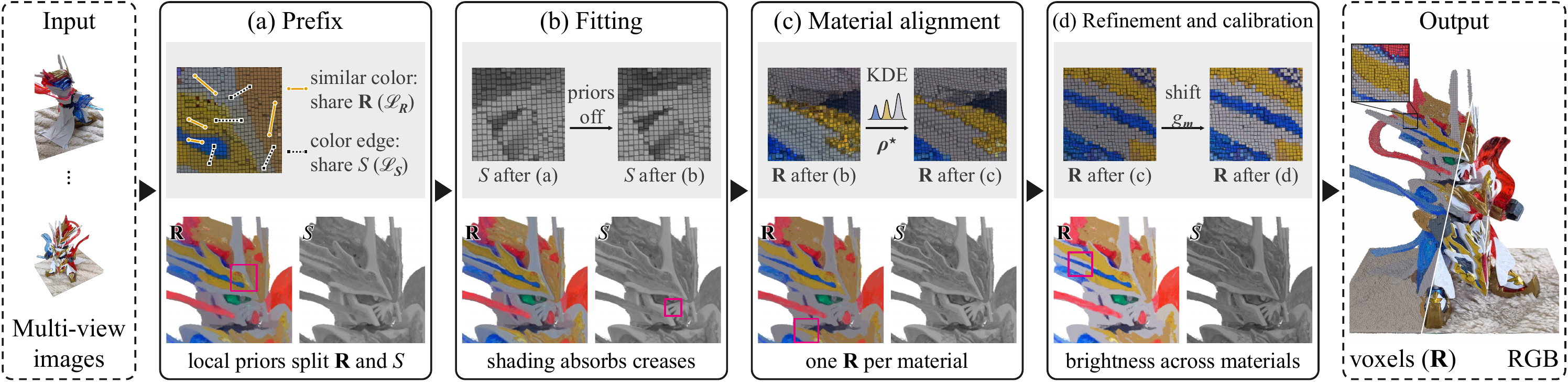}
	\caption{Overview of IntrinsicGrid on a phone capture. 
		Four training stages optimize one sparse voxel grid of density, reflectance, shading, and residual.
		In each stage, the top row shows the voxels inside the magenta box of the bottom row, 
		which displays reflectance $\mathbf{R}$ and shading $S$ after that stage.}
	\label{fig:overview}
\end{figure*}

\section{Method}
\label{sec:method}
IntrinsicGrid reconstructs a static scene from posed RGB images on one sparse voxel grid storing density,
reflectance, shading, and residual (Section~\ref{subsec:grid_render}).
Figure~\ref{fig:overview} shows the four sequential training stages that resolve the three ambiguities of Section~\ref{sec:introduction}.
First, coarse-to-fine prefix training builds scene geometry and applies 3D observed-color priors for an initial local split,
followed by fine-grid fitting to sharpen shading details (Section~\ref{subsec:spatial_priors}).
Next, KDE material extraction groups surface voxels into materials and regions,
and alignment unifies reflectance across separated parts of each material (Section~\ref{subsec:material_alignment}).
Finally, residual refinement captures remaining view-dependent effects,
and boundary calibration sets the relative brightness across materials (Section~\ref{subsec:lifecycle}).

\subsection{Intrinsic Voxel Representation}
\label{subsec:preliminaries}
\label{subsec:grid_render}
Following Plenoxels~\cite{plenoxels}, we store scene attributes on a sparse 3D voxel grid and query ray samples by trilinear interpolation.
Along ray $r$, $N$ samples are composited as
\begin{equation}
	\label{eq:volume_rendering}
	\widehat{\mathbf{C}}(r)=\sum_{i=1}^{N}w_i\mathbf{c}_i+T_{N+1}\mathbf{c}_{\mathrm{bg}},
	\qquad w_i=T_i\alpha_i,
\end{equation}
where $\mathbf{c}_i$ and $\sigma_i$ are the color and density of sample $i$, $\alpha_i=1-\exp(-\sigma_i\delta_i)$,
$T_i=\exp(-\sum_{j<i}\sigma_j\delta_j)$, $\delta_i$ is the step size,
and $\mathbf{c}_{\mathrm{bg}}$ is the background color.
Training starts on a coarse grid and alternates optimization with pruning and upsampling so active voxels stay near visible surfaces.

Each voxel $v$ stores a density $\sigma_v$, an RGB log-reflectance $\boldsymbol{\rho}_v$,
a scalar log-shading $\ell_v$, and spherical-harmonic (SH) residual coefficients $\mathbf{h}_{v,b}$,
with $\mathbf{R}_v=\exp(\boldsymbol{\rho}_v)$ and $S_v=\exp(\ell_v)$.
The color of sample $i$ combines the diffuse term $\mathbf{R}_iS_i$ with a view-dependent residual:
\begin{equation}
	\label{eq:sample_decomposition}
	\mathbf{c}_i=\mathbf{R}_i S_i+\mathbf{Re}_i(\mathbf{d}),
\end{equation}
where subscript $i$ denotes trilinear interpolation at sample $i$,
performed in the log domain for reflectance and shading.
Here, $\mathbf{R}_i$ and $S_i$ are view independent,
while $\mathbf{Re}_i(\mathbf{d})$ models view-dependent effects such as highlights along direction $\mathbf{d}$:
\begin{equation}
	\label{eq:residual_field}
	\mathbf{Re}_i(\mathbf{d})=\sum_{b\in\mathcal{B}}{\mathbf{h}}_{i,b}Y_b(\mathbf{d}),
\end{equation}
where $\mathcal{B}\subseteq\{0,\ldots,8\}$ indexes the active degree-2 real SH basis functions $Y_b$, rescaled as in DCSHARP~\cite{hasssan2026dcsharp}.
During the optimization of reflectance and shading, $\mathcal{B}=\{1,\ldots,8\}$ excludes the constant basis $Y_0$,
so view-independent color stays mainly in $\mathbf{R}S$.
Residual refinement adds $Y_0$ after reflectance and shading are frozen (Section~\ref{subsec:lifecycle}).
Reflectance, shading, and residual are all in the display sRGB space of the training images for appearance editing.

We supervise rendered colors with the mean squared error $\mathcal{L}_{\mathrm{rgb}}$ against observed pixel colors.
However, $\mathcal{L}_{\mathrm{rgb}}$ constrains only the product $\mathbf{R}S$,
so opposite rescaling by any factor $a>0$ leaves rendered colors unchanged:
\begin{equation}
	\label{eq:scale_ambiguity}
	\mathbf{R}S=(a\mathbf{R})(S/a).
\end{equation}
Optimizing in the log domain keeps $\mathbf{R}$ and $S$ positive and turns the scale $a$ into an additive shift.
Throughout training, the loss $\mathcal{L}_{\mathrm{res}}$ penalizes the mean squared rendered residual
$\sum_i w_i\mathbf{Re}_i(\mathbf{d})$ over training rays so the residual stays small.

\subsection{Initial Decomposition from Observed Colors}
\label{subsec:spatial_priors}
The prefix stage constrains the relative scale factors between neighboring surface voxels from multi-view chromaticity cues.
Under the gray-shading assumption, shading scales the linear RGB channels equally, a property that holds closely in sRGB on well-lit surfaces.
Dividing an RGB color by its channel sum gives the chromaticity $\chi(\cdot)$ and cancels this scale factor.
Wherever the view-dependent residual is small,
a surface point has the same chromaticity in its observed color and reflectance.

\textit{Observed-color cache.}
For each training ray,
we take the sample with maximum rendering weight $w_i$ as the visible surface point and distribute the pixel color to its eight surrounding voxels using trilinear weights.
Summing these weights over all training rays gives the observation support $Q_v$ of voxel $v$,
and the weighted average of pixel colors gives its mean observed color $\bar{\mathbf{o}}_v$.
Normalizing $Q_v$ by the median support $\widetilde Q$ of active-density voxels yields a confidence weight $\widehat Q_v=1-\exp(-Q_v/\widetilde Q)$.
As chromaticity is less reliable in dark regions,
we follow Live Intrinsic Video~\cite{liveintrinsic} and assign each pixel an intensity weight $\eta=1-0.8(1-I)$ for intensity $I\in[0,1]$,
averaged into $\bar\eta_v$ per voxel.
We rebuild this cache periodically as geometry updates.

\textit{Local priors.}
Voxels exceeding density and support thresholds form the surface voxel set $\mathcal{V}_s$,
and axis-adjacent pairs in $\mathcal{V}_s$ form the 3D neighbor set $\mathcal{E}$.
Comparing 3D neighbors in $\mathcal{E}$ avoids linking pixels across depth discontinuities.
For each pair $(u,v)\in\mathcal{E}$,
pair confidence $q_{uv}=\sqrt{\widehat Q_u\widehat Q_v}$ is high when both voxels are well observed,
and chromaticity similarity $\gamma_{uv}=\exp[-\kappa\|\chi(\bar{\mathbf{o}}_u)-\chi(\bar{\mathbf{o}}_v)\|_2]$ ($\kappa>0$) measures how closely their observed chromaticities match.
We define pairwise reflectance and shading priors as
\begin{align}
	\label{eq:edge_reflectance_prior}
	\mathcal{L}_R&=\frac{1}{Z_R}\sum_{(u,v)\in\mathcal{E}}q_{uv}\gamma_{uv}
	\phi_R(\boldsymbol{\rho}_u-\boldsymbol{\rho}_v),\\
	\label{eq:edge_shading_prior}
	\mathcal{L}_S&=\frac{1}{Z_S}\sum_{(u,v)\in\mathcal{E}}q_{uv}\eta_{uv}(1-\gamma_{uv})(\ell_u-\ell_v)^2,
\end{align}
where $\eta_{uv}=(\bar\eta_u+\bar\eta_v)/2$,
and the sub-quadratic penalty $\phi_R(\mathbf{z})=\|\mathbf{z}\|_2^p$ ($0<p<1$) preserves sharp reflectance edges better than a squared norm.
Neighboring voxels with similar observed chromaticity (high $\gamma_{uv}$) likely share a surface color~\cite{shen2008intrinsic,liveintrinsic},
so $\mathcal{L}_R$ encourages matching reflectance.
Conversely, a chromaticity change (low $\gamma_{uv}$) indicates a color boundary,
where $\mathcal{L}_S$ encourages smooth shading.
An anchor prior also pulls the reflectance chromaticity of each surface voxel toward its observed chromaticity:
\begin{equation}
	\label{eq:voxel_chromaticity_prior}
	\mathcal{L}_{\chi}=\frac{1}{Z_{\chi}}\sum_{v\in\mathcal{V}_s}
	\widehat Q_v\bar\eta_v\,e_v,
\end{equation}
with $e_v=\|\chi(\mathbf{R}_v)-\chi(\bar{\mathbf{o}}_v)\|_2^2$.
On dark, nearly gray voxels where low $\bar\eta_v$ weakens chromaticity guidance,
we replace $e_v$ with the squared distance between $\mathbf{R}_v$ and a fixed dark gray (the dark-neutral prior) to prevent color drift.
Each normalizer $Z$ sums the weights in its term,
with all weights detached from gradients.
The prefix minimizes
\begin{equation}
	\label{eq:prefix_objective}
	\mathcal{L}_{\mathrm{pre}}=\mathcal{L}_{\mathrm{rgb}}+\lambda_R\mathcal{L}_R+\lambda_S\mathcal{L}_S+\lambda_\chi\mathcal{L}_\chi
	+\lambda_{\mathrm{res}}\mathcal{L}_{\mathrm{res}}+\mathcal{L}_{\mathrm{geo}},
\end{equation}
where the $\lambda$ values weight each prior,
and $\mathcal{L}_{\mathrm{geo}}$ combines the density regularizers of Plenoxels~\cite{plenoxels} with the distortion loss of Mip-NeRF 360~\cite{barron2022mipnerf360}.
On forward-facing LLFF scenes,
we add total-variation terms on log-reflectance, log-shading,
and residual coefficients during the prefix and fitting stages to keep weakly observed background regions smooth~\cite{plenoxels}.

\textit{Fitting.}
\label{subsec:fitting}
At the finest grid resolution,
fitting optimizes $\mathcal{L}_{\mathrm{rgb}}$, $\mathcal{L}_{\mathrm{res}}$,
and $\mathcal{L}_{\mathrm{geo}}$ (plus total variation on LLFF) without the local priors.
At geometric creases,
slight chromaticity shifts can cause $\mathcal{L}_S$ to smooth sharp shading drops and push darkening into nearby reflectance.
Turning off the local priors during fitting lets shading absorb this crease darkening and keeps surrounding reflectance uniform (supplementary material).

\begin{figure*}[!t]
	\centering
	\includegraphics[width=\textwidth]{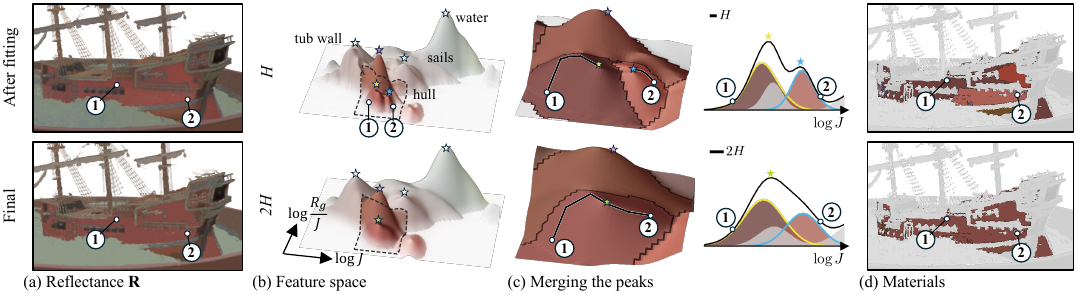}
	\caption{KDE material extraction on Ship at bandwidths $H$ (top) and $2H$ (bottom).
	(a) Reflectance after fitting (top) and final reflectance (bottom), with voxel \ding{172} on the main hull and \ding{173} on a brighter part.
	(b) Log-scale KDE summed along $\log(R_r/J)$, with stars at peaks.
	(c) Zoom of the dashed box in (b). Voxels climb to peaks along black paths, dark lines bound the basins (colors exaggerate reflectance differences fourfold),
	and curves plot the KDE along $\log J$ below the bandwidth bar. Peaks \ding{172} and \ding{173} merge at $2H$.
	(d) Materials. Each connected part of one color is a region.}
	\label{fig:kde}
\end{figure*}

\subsection{KDE Materials and Reflectance Alignment}
\label{subsec:material_alignment}
Local priors act only between neighboring voxels,
so separated or shadowed parts of one surface can finish fitting at different brightness levels.
After fitting,
we estimate the reflectance distribution of surface voxels via KDE,
group voxels into materials and connected regions,
and align each material to one reflectance.

\textit{Materials.}
We represent each surface voxel in KDE feature space by its log-intensity and two log-color ratios:
\begin{equation}
	\label{eq:kde_features}
	\mathbf{x}_v=\left(\log J_v,\,\log\frac{R_{v,\mathrm{r}}}{J_v},\,\log\frac{R_{v,\mathrm{g}}}{J_v}\right),
\end{equation}
where $J_v$ is the channel mean of $\mathbf{R}_v$, and $R_{v,\mathrm{r}}$ and $R_{v,\mathrm{g}}$ are its red and green channels.
The blue ratio is then redundant.
Scaling $\mathbf{R}_v$ by $a$ shifts only $\log J_v$,
so shadowed and lit parts of a colored surface differ in $\log J_v$ but share the two color ratios.
We compute a confidence-weighted ($\widehat Q_v$) Gaussian KDE $p_H$ over $\mathcal{V}_s$ on a 3D feature histogram.
Unlike single-bandwidth clustering,
the bandwidth $H$ sets one scale per feature via Scott's rule~\cite{scott1992multivariate} using the median absolute deviation,
which adapts separately to intensity and chromaticity spread.
Each surface voxel climbs $p_H$ from bin to bin until reaching a local peak,
and voxels sharing a peak form one fine-level material.
This histogram hill climbing approximates Gaussian mean shift and determines the number of materials directly from the data (Fig.~\ref{fig:kde}(b) and (c)).

A coarser pass evaluates the KDE at bandwidth $2H$ to merge shadowed and lit peaks of one surface without merging distinct materials of similar color.
Each peak at $H$ climbs to a peak at $2H$,
and fine materials sharing a $2H$ peak become merge candidates.
We define the valley between two candidate peaks as the minimum of $p_H$ along the line segment connecting them on the histogram.
We initialize each fine material as its own group (represented by its highest peak) and process candidate pairs from highest to lowest valley. 
Two groups merge whenever their valley reaches at least $\tau$ times the lower group peak.
Intermediate-brightness voxels bridge shadowed and lit parts of one surface and maintain a high valley,
whereas distinct materials of similar color have few voxels in between and stay separated by a deep valley.
Each $2H$ material is a union of $H$ materials and also merges surfaces that share chromaticity across brightness levels.
We use the $2H$ level for alignment and calibration on all datasets,
and expose both levels for editing.

\textit{Regions.}
Using fixed 3D voxel adjacency,
we divide each material into spatially connected components called regions (Fig.~\ref{fig:kde}(d)) so edits can target individual object parts.
Tiny regions merge into an adjacent region of the same $2H$ material,
and labels propagate to connected voxels with active density or training-view observations.
Remaining voxels stay unlabeled.
On average, the largest 13, 6, and 21 materials contain 95\% of labeled voxels on NeRF-Synthetic, Synthetic4Relight, and LLFF, respectively.

\textit{Alignment.}
This stage pulls the reflectance of each material toward a shared target called the teacher reflectance.
For voxel $v$ with material label $m(v)$ and the set $\mathcal{M}_{m(v)}$ of labeled voxels in that material,
the teacher log-reflectance is the $\widehat Q$-weighted material mean:
\begin{equation}
	\label{eq:alignment_target}
	\boldsymbol{\rho}^{\star}_v=\frac{\sum_{u\in\mathcal{M}_{m(v)}}\widehat Q_u\boldsymbol{\rho}_u}
	{\sum_{u\in\mathcal{M}_{m(v)}}\widehat Q_u},
\end{equation}
while unlabeled voxels keep their pre-alignment log-reflectance as $\boldsymbol{\rho}^{\star}_v$.
Let $\widehat{\mathbf{R}}(r)=\sum_i w_i\mathbf{R}_i$ be the foreground reflectance composited along ray $r$,
and $\widehat{\mathbf{R}}^{\star}(r)$ be the corresponding composite using $\boldsymbol{\rho}^{\star}$.
The alignment loss $\mathcal{L}_{\mathrm{align}}$ measures the mean squared difference between $\widehat{\mathbf{R}}(r)$ and $\widehat{\mathbf{R}}^{\star}(r)$ across training rays.
In this stage, $\mathcal{L}_{\mathrm{align}}$ updates reflectance and $\mathcal{L}_{\mathrm{rgb}}$ updates shading to preserve rendered colors.
As each material approaches one reflectance,
intra-material variations move into shading,
as in piecewise-constant reflectance models~\cite{land1971lightness,garces2012clustering,intrinsicnerf}.

\subsection{Residual Refinement and Brightness Calibration}
\label{subsec:lifecycle}
After alignment, we freeze density, reflectance, and shading,
append zero-initialized coefficients for the constant basis $Y_0$,
and refine all residual coefficients using $\mathcal{L}_{\mathrm{rgb}}$ and $\mathcal{L}_{\mathrm{res}}$.
With reflectance fixed,
$Y_0$ captures view-independent color shifts beyond gray shading without changing the materials.

Alignment unifies reflectance within each material,
but one scale factor $a$ in Eq.~\eqref{eq:scale_ambiguity} remains free per material.
Following Garces \textit{et al.}~\cite{garces2012clustering},
we assume shading continuity across material boundaries and solve for one log shift $g_m$ per material:
\begin{equation}
	\label{eq:material_calibration}
	\min_{\{g_m\}}\ \sum_{(m,n)}\omega_{mn}(g_m-g_n-\Delta_{mn})^2
	+\lambda_g\sum_m g_m^2,
\end{equation}
where $\Delta_{mn}$ is the weighted median of $\ell_u-\ell_v$ over neighboring voxel pairs $(u,v)$ with $u$ in material $m$ and $v$ in material $n$,
and $\omega_{mn}$ increases with the support of well-observed boundary pairs.
Material pairs sharing enough boundary edges enter the sum,
and taking the weighted median keeps $\Delta_{mn}$ stable when isolated boundary segments cross creases or shadow edges.
These active material pairs form a boundary graph.
Within each connected component,
boundary differences determine the shifts up to one shared offset,
which the small $\lambda_g$ regularizer centers at zero while keeping isolated materials at their post-alignment brightness.
On NeRF-Synthetic, 22\% of the extracted materials share enough boundaries to receive nonzero shifts,
and these materials cover 98.9\% of all labeled voxels.
Labeled voxels take $g_v=g_{m(v)}$, and neighbor averaging extends the solved shifts to unlabeled voxels.

Boundary differences constrain only relative scales between materials.
A global constant $c$ at the end of training sets the 75\% quantile of calibrated shading to one.
Well-lit surfaces then have shading near one and reflectance close to their observed color.
Updating $\boldsymbol{\rho}'_v=\boldsymbol{\rho}_v+(g_v+c)\mathbf{1}$ and $\ell'_v=\ell_v-g_v-c$ completes calibration without changing $\mathbf{R}_vS_v$ or the voxel residual.

\textit{Implementation.}
\label{subsec:training}
\label{subsec:optimization_cuda}
Custom CUDA kernels implement rendering and the priors,
and a sparse optimizer updates only the voxels that receive gradients in each step.

\section{Experiments}
\label{sec:experiments}
\label{subsec:setup}
\textit{Datasets.}
We evaluate IntrinsicGrid on two synthetic object benchmarks with ground-truth albedo and on 
eight real forward-facing scenes. 
TensoIR and GS-IR assume environment-map lighting,
so we re-render seven objects from \emph{NeRF-Synthetic}~\cite{nerf}
(excluding Hotdog, which appears in Synthetic4Relight) under the ``city'' environment map of TensoIR~\cite{tensoir} with ground-truth material base colors.
\emph{Synthetic4Relight}~\cite{invrender} provides four additional objects with albedo references.
Both object benchmarks use $800\times800$ images on a white background with their official splits (100 to 200 training views and 200 test views).
\emph{LLFF}~\cite{llff} provides eight real forward-facing scenes at $1008\times756$ for novel view synthesis (NVS) and qualitative decomposition.
Following NeRF~\cite{nerf} and Plenoxels~\cite{plenoxels}, we hold out every eighth image for testing and define the grid in normalized device coordinates.
We also show qualitative decompositions on two objects and two forward-facing scenes captured with an iPhone 15 Pro using COLMAP~\cite{colmap} poses and SAM~2~\cite{sam2} object masks (supplementary material).

\textit{Baselines.}
We compare against eight baselines across three groups using their official code and recommended settings (Intrinsic-GS~\cite{intrinsicgs} has no public code).
The single-image intrinsic methods are Ordinal Shading~\cite{careaga2023ordinal}, Colorful Diffuse~\cite{colorfulshading}, and IntrinsicDiffusion~\cite{intrinsicdiffusion},
which decompose each ground-truth test view independently and cannot render novel views.
The inverse rendering baselines are TensoIR~\cite{tensoir} and GS-IR~\cite{gsir},
and we evaluate their estimated physical albedo as reflectance.
The 3D intrinsic baselines are IntrinsicNeRF~\cite{intrinsicnerf}, Intrinsic PAPR~\cite{intrinsicpapr}, and Lanvin \textit{et al.}~\cite{intrinsic3dgs}.
We evaluate Lanvin \textit{et al.} on LLFF because it requires continuous video, 
and evaluate Intrinsic PAPR on the two object benchmarks because its official code provides no setup for forward-facing scenes. 
Reported training times for both methods exclude external albedo and depth prediction (19 to 40~min for Intrinsic PAPR and 2.5 to 3.3~min for Lanvin \textit{et al.}).
IntrinsicNeRF and Intrinsic PAPR also train with ground-truth foreground masks, whereas IntrinsicGrid uses RGB images alone.

\begin{table*}[!t]
\centering
\caption{Results on object datasets (scene means, Train in minutes). Reflectance is scored on 180 test views as estimated (Raw), after the brightness rule (Rule), and after one shared (Scalar) or per-channel (Corr.) factor fitted to ground truth on 20 other views. Higher PSNR and SSIM and lower LPIPS and Train are better. Bold marks the best value per column. --: not applicable.}
\label{tab:objects}
\fontsize{7.5}{9}\selectfont
\setlength{\tabcolsep}{1.8pt}
\begin{tabular}{l*{20}{c}}
\toprule
& \multicolumn{10}{c}{NeRF-Synthetic} & \multicolumn{10}{c}{Synthetic4Relight}\\
\cmidrule(lr){2-11}\cmidrule(lr){12-21}
& \multicolumn{4}{c}{Novel view synthesis} & \multicolumn{3}{c}{Raw reflectance} & \multicolumn{3}{c}{Scaled refl. PSNR} & \multicolumn{4}{c}{Novel view synthesis} & \multicolumn{3}{c}{Raw reflectance} & \multicolumn{3}{c}{Scaled refl. PSNR}\\
\cmidrule(lr){2-5}\cmidrule(lr){6-8}\cmidrule(lr){9-11}\cmidrule(lr){12-15}\cmidrule(lr){16-18}\cmidrule(lr){19-21}
Method & PSNR & SSIM & LPIPS & Train & PSNR & SSIM & LPIPS & Rule & Scalar & Corr. & PSNR & SSIM & LPIPS & Train & PSNR & SSIM & LPIPS & Rule & Scalar & Corr.\\
\midrule
Ordinal Shading~\cite{careaga2023ordinal} & -- & -- & -- & -- & 21.02 & 0.921 & 0.079 & 22.10 & 24.27 & 24.27 & -- & -- & -- & -- & 23.66 & 0.945 & 0.094 & 24.61 & 25.65 & 27.42 \\
Colorful Diffuse~\cite{colorfulshading} & -- & -- & -- & -- & 19.86 & 0.926 & \textbf{0.070} & 21.66 & 24.44 & 24.51 & -- & -- & -- & -- & 23.38 & 0.939 & 0.095 & 24.01 & 24.75 & 27.08 \\
IntrinsicDiffusion~\cite{intrinsicdiffusion} & -- & -- & -- & -- & 20.98 & 0.930 & 0.078 & 22.76 & 25.45 & 25.64 & -- & -- & -- & -- & 22.79 & 0.935 & 0.104 & 23.19 & 23.69 & 26.63 \\
\cmidrule{1-21}
TensoIR~\cite{tensoir} & 29.26 & 0.948 & 0.059 & 124.6 & 21.06 & 0.923 & 0.085 & 21.41 & 24.27 & 25.12 & 36.46 & 0.978 & 0.047 & 127.2 & 23.05 & \textbf{0.950} & \textbf{0.082} & \textbf{28.17} & \textbf{29.87} & \textbf{31.15} \\
GS-IR~\cite{gsir} & 29.85 & 0.948 & 0.058 & 19.7 & 20.60 & 0.908 & 0.097 & 21.94 & 24.17 & 24.41 & 37.28 & \textbf{0.979} & 0.046 & 16.4 & 23.24 & 0.941 & 0.106 & 24.57 & 25.54 & 27.93 \\
\cmidrule{1-21}
IntrinsicNeRF~\cite{intrinsicnerf} & 28.96 & 0.936 & 0.100 & 343.2 & 21.57 & 0.930 & 0.075 & 21.86 & 25.24 & 25.25 & 35.49 & 0.967 & 0.068 & 309.3 & 23.49 & 0.931 & 0.117 & 24.22 & 25.17 & 27.44 \\
Intrinsic PAPR~\cite{intrinsicpapr} & \textbf{31.48} & \textbf{0.966} & \textbf{0.038} & 1986.3 & 18.54 & 0.902 & 0.095 & 21.18 & 23.64 & 23.62 & 34.80 & 0.977 & \textbf{0.029} & 1987.7 & 22.36 & 0.936 & 0.104 & 24.66 & 24.45 & 26.29 \\
\midrule
Ours (prefix) & 31.19 & 0.951 & 0.060 & \textbf{4.7} & 21.22 & 0.931 & 0.076 & 23.17 & 25.63 & 25.70 & 36.87 & 0.974 & 0.052 & \textbf{1.5} & 22.52 & 0.929 & 0.120 & 24.46 & 25.50 & 27.14 \\
Ours (full) & 31.44 & 0.953 & 0.057 & 6.8 & \textbf{23.39} & \textbf{0.937} & \textbf{0.070} & \textbf{24.22} & \textbf{26.89} & \textbf{27.00} & \textbf{37.61} & 0.975 & 0.048 & 3.7 & \textbf{25.37} & 0.936 & 0.107 & 25.04 & 25.95 & 27.78 \\
\bottomrule
\end{tabular}
\end{table*}

\textit{Evaluation.}
We measure NVS quality across all test views using peak signal-to-noise ratio (PSNR), structural similarity (SSIM)~\cite{ssim}, and learned perceptual image patch similarity (LPIPS) on VGG features~\cite{lpips}.
Intrinsic methods use different global brightness conventions,
so we evaluate test-view reflectance on 180 test views under four settings (holding out 20 test views to fit ground-truth scales where applicable),
matching the columns of Table~\ref{tab:objects}. 
(i) \emph{Raw} scores exported reflectance directly without ground-truth fitting and serves as our primary metric.
(ii) \emph{Rule} applies a shared, reference-free brightness normalization to every method.
	 			 It estimates pixel shading as the RGB channel mean divided by the reflectance channel mean,
				 and scales reflectance by one scene-level factor so the 75\% shading quantile across test pixels equals one.
(iii) \emph{Scalar} fits one shared RGB factor per scene to ground truth by least squares on the 20 held-out views,
					which removes global brightness offsets and tests color balance.
(iv) \emph{Corr.} fits one factor per RGB channel on the 20 views following NeRFactor~\cite{nerfactor} and TensoIR~\cite{tensoir}
				  to remove both brightness and global color-tint ambiguities.
Hyperparameters not inherited from prior work are tuned by raw reflectance PSNR on the NeRF-Synthetic validation views and fixed across all datasets.
All methods are timed on one NVIDIA RTX PRO 6000 Blackwell Max-Q GPU,
and IntrinsicGrid reports means over three seeds (full protocol and per-scene results in the supplementary material).

\subsection{Reflectance and Novel View Synthesis}
\label{subsec:reflectance_results}
\label{subsec:nvs_results}
\begin{figure*}[!tp]
	\centering
	\includegraphics[width=\textwidth]{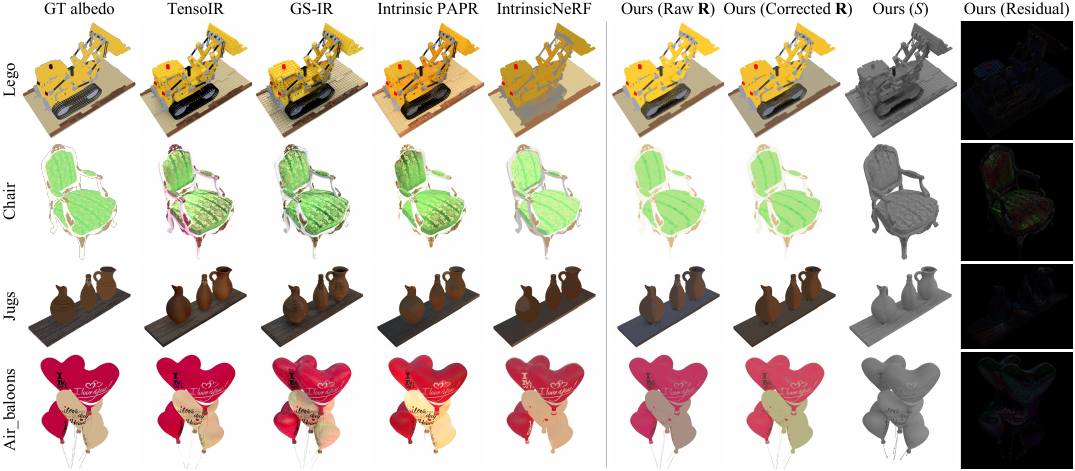}
	\caption{Decomposition on the object datasets. Left: GT albedo and corrected baselines. Right: our raw and corrected reflectance (R), shading (S), and residual.}
	\label{fig:decomposition_comparison}
\end{figure*}
Table~\ref{tab:objects} and Fig.~\ref{fig:decomposition_comparison} compare performance on the object benchmarks.
IntrinsicGrid achieves the highest \emph{Raw} reflectance PSNR on both datasets,
1.82~dB above IntrinsicNeRF on NeRF-Synthetic and 1.71~dB above Ordinal Shading on Synthetic4Relight,
with the best raw SSIM and LPIPS on NeRF-Synthetic.
Under per-channel correction (\emph{Corr.}),
IntrinsicGrid retains the highest PSNR on NeRF-Synthetic (27.00~dB),
while on Synthetic4Relight (27.78~dB) it is within 0.15~dB of GS-IR and trails TensoIR by 3.37~dB.

Comparing \emph{Raw} with \emph{Rule}, \emph{Scalar}, and \emph{Corr.} separates structural decomposition quality from global scale offsets.
TensoIR optimizes albedo jointly with environment lighting,
so a brighter light estimate scales down its raw albedo.
On Synthetic4Relight, \emph{Corr.} raises TensoIR by 8.10~dB, and \emph{Rule} raises it to 28.17~dB, ahead of IntrinsicGrid (25.04~dB).
On NeRF-Synthetic, IntrinsicGrid leads every baseline in all four settings,
and exceeds second-best IntrinsicDiffusion under \emph{Rule} (24.22 vs.\ 22.76~dB) and \emph{Scalar} (26.89 vs.\ 25.45~dB).

At the scene level, IntrinsicGrid achieves the highest \emph{Corr.} PSNR on Synthetic4Relight Jugs (32.89~dB), whereas TensoIR leads on Air\_baloons and Chair.
On Air\_baloons, lighting tint differs across materials and leaves the light balloons slightly warm in raw reflectance. 
Fitting one global per-channel \emph{Corr.} scale across both light and red balloons then shifts the light balloons greenish (Fig.~\ref{fig:decomposition_comparison}).
Piecewise-constant alignment also transfers intra-material textures, such as balloon lettering and wood grain on Jugs, into shading,
which explains the lower raw SSIM and higher LPIPS on textured surfaces.

Single-image predictors score competitively on per-view averages, yet per-view metrics overlook 3D consistency.
As shown in Fig.~\ref{fig:consistency}, their predicted albedo changes across views of the same surface,
whereas IntrinsicGrid renders view-consistent reflectance from one shared voxel grid.

For NVS, IntrinsicGrid has the highest PSNR on Synthetic4Relight (37.61~dB, +0.33~dB over GS-IR) and is within 0.04~dB of Intrinsic PAPR on NeRF-Synthetic (which leads in SSIM and LPIPS).
On real LLFF scenes (Table~\ref{tab:llff}),
IntrinsicGrid outperforms IntrinsicNeRF by 0.66~dB and Lanvin \textit{et al.} by 4.15~dB in PSNR, with the best SSIM and LPIPS.
On all datasets, the prefix reaches most of the final NVS quality, and later stages mainly improve reflectance.

\begin{table}[!t]
\centering
\caption{Novel view synthesis and efficiency on LLFF (scene means, Train in minutes). Higher PSNR, SSIM, and FPS and lower LPIPS and Train are better. Bold marks the best value per column.}
\label{tab:llff}
\fontsize{7.5}{9}\selectfont
\setlength{\tabcolsep}{4pt}
\begin{tabular}{l*{5}{c}}
\toprule
Method & PSNR & SSIM & LPIPS & Train & FPS\\
\midrule
IntrinsicNeRF~\cite{intrinsicnerf} & 25.42 & 0.777 & 0.305 & 249.9 & 0.092 \\
Lanvin \textit{et al.}~\cite{intrinsic3dgs} & 21.93 & 0.719 & 0.328 & 16.8 & \textbf{79.1} \\
\midrule
Ours (prefix) & 26.01 & \textbf{0.823} & 0.232 & \textbf{6.7} & 24.1 \\
Ours (full) & \textbf{26.08} & 0.822 & \textbf{0.230} & 8.9 & 24.9 \\
\bottomrule
\end{tabular}
\end{table}

\subsection{Ablation Study}
\label{subsec:ablations}
\label{subsec:conference}
Table~\ref{tab:ablations} ablates individual components on NeRF-Synthetic (variant details in the supplementary material).
The post-prefix stages raise \emph{Raw} and \emph{Corr.} reflectance PSNR by 2.17~dB and 1.30~dB in 2.1~minutes.
Compared with our conference version~\cite{intrinsicgrid_icassp} at the same $512^3$ resolution,
the prefix alone gains 3.72~dB in NVS PSNR and 3.02~dB / 1.17~dB in \emph{Raw} / \emph{Corr.} PSNR.
Full training drops from 227.5 to 6.8~minutes, and rendering speeds up from 0.20 to 30.1~FPS.
\begin{table}[!t]
\centering
\caption{Ablations on NeRF-Synthetic (scene means, Train in minutes). Higher PSNR and SSIM, lower LPIPS and Train are better.}
\label{tab:ablations}
\fontsize{7.5}{9}\selectfont
\setlength{\tabcolsep}{2.1pt}
\begin{tabular}{l*{8}{c}}
\toprule
& \multicolumn{3}{c}{Novel view synthesis} & \multicolumn{3}{c}{Raw reflectance} & Corr. &\\
\cmidrule(lr){2-4}\cmidrule(lr){5-7}\cmidrule(lr){8-8}
Variant & PSNR & SSIM & LPIPS & PSNR & SSIM & LPIPS & PSNR & Train\\
\midrule
Conference version & 27.47 & 0.921 & 0.149 & 18.20 & 0.892 & 0.113 & 24.53 & 227.5 \\
Ours (prefix) & 31.19 & 0.951 & 0.060 & 21.22 & 0.931 & 0.076 & 25.70 & 4.7 \\
\midrule
w/o residual & 28.45 & 0.939 & 0.073 & 23.24 & 0.935 & 0.077 & 27.24 & 5.4 \\
w/ $Y_0$ from start & 31.49 & 0.953 & 0.056 & 23.46 & 0.938 & 0.070 & 27.07 & 7.2 \\
\midrule
w/o local priors & 31.59 & 0.954 & 0.055 & 22.37 & 0.927 & 0.083 & 26.70 & 5.8 \\
w/ ray-level priors & 31.45 & 0.952 & 0.057 & 20.99 & 0.928 & 0.073 & 25.84 & 8.7 \\
w/o dark-neutral prior & 31.44 & 0.953 & 0.057 & 23.36 & 0.937 & 0.071 & 27.00 & 6.8 \\
w/ priors in fitting & 31.38 & 0.952 & 0.058 & 22.55 & 0.934 & 0.072 & 26.33 & 7.1 \\
\midrule
w/o valley threshold & 31.42 & 0.952 & 0.058 & 23.22 & 0.936 & 0.072 & 27.20 & 6.9 \\
w/o alignment & 31.43 & 0.952 & 0.057 & 23.43 & 0.935 & 0.079 & 26.41 & 6.5 \\
\midrule
Ours (full) & 31.44 & 0.953 & 0.057 & 23.39 & 0.937 & 0.070 & 27.00 & 6.8 \\
\bottomrule
\end{tabular}
\end{table}

In the appearance model,
removing the view-dependent residual forces $\mathbf{R}S$ to fit highlights and lowers NVS PSNR by 2.99~dB, 
although merging all of Mic into one dark material raises \emph{Corr.} PSNR by 0.24~dB. 
Including $Y_0$ from the start leaves metrics nearly unchanged,
but raises the view-independent residual share from 0.5\% to 2.7\% (supplementary material).
Adding $Y_0$ only in final refinement keeps diffuse color inside $\mathbf{R}S$ for editing.
Among the prefix priors, removing all local priors slightly raises NVS PSNR (+0.15~dB) via unconstrained color fitting,
but reduces \emph{Raw} and \emph{Corr.} reflectance PSNR by 1.02~dB and 0.30~dB.
Replacing 3D voxel-neighbor priors with 2D ray-level priors on $8\times8$ rendered patches lowers \emph{Raw} and \emph{Corr.} PSNR by 2.40~dB and 1.16~dB,
showing the advantage of 3D surface neighbors and multi-view cached colors over 2D patches.
The dark-neutral prior prevents subtle color drift on dark gray parts with negligible change in mean PSNR.
Keeping local priors active during fine fitting (`w/ priors in fitting') lowers \emph{Raw} and \emph{Corr.} PSNR by 0.84~dB and 0.67~dB as crease darkening remains in reflectance.
In material extraction, removing the valley threshold ($\tau=0$) merges surfaces of similar chromaticity across brightness gaps, 
such as the dark seat and light stand on Drums or the grille and body on Mic. 
This over-merging lowers \emph{Raw} PSNR by 0.17~dB, whereas \emph{Corr.} PSNR rises by 0.20~dB because Mic has a uniform black reference.
Skipping material alignment reduces \emph{Corr.} PSNR by 0.59~dB as lit and shadowed parts of a material retain uneven brightness.

Table~\ref{tab:calibration} isolates the per-material boundary shifts $g_m$ and the global 75\%-quantile shift $c$ on the same trained grids.
\begin{table}[!t]
\centering
\caption{Ablation of the boundary shifts $g_m$ and the global quantile shift $c$ on the same trained models (reflectance PSNR, means over scenes).  When $g_m$ is omitted, $c$ is re-solved.}
\label{tab:calibration}
\fontsize{7.5}{9}\selectfont
\setlength{\tabcolsep}{4pt}
\begin{tabular}{l*{4}{c}}
\toprule
& \multicolumn{2}{c}{NeRF-Synthetic} & \multicolumn{2}{c}{Synthetic4Relight}\\
\cmidrule(lr){2-3}\cmidrule(lr){4-5}
Calibration & Raw & Corr. & Raw & Corr.\\
\midrule
Prefix & 21.22 & 25.70 & 22.52 & 27.14 \\
Prefix + $c$ & 22.52 & 25.77 & 24.61 & 27.16 \\
\midrule
Full w/o calibration & 21.17 & 26.00 & 22.53 & 27.52 \\
Full + $c$ & 22.52 & 26.02 & 25.12 & 27.54 \\
Full + $g_m$ & 22.24 & \textbf{27.00} & 22.80 & 27.75 \\
Full + $c$ + $g_m$ (ours) & \textbf{23.39} & \textbf{27.00} & \textbf{25.37} & \textbf{27.78} \\
\bottomrule
\end{tabular}
\end{table}

Per-channel ground-truth fitting nearly absorbs the global constant $c$, so \emph{Corr.} mainly evaluates relative brightness between materials, where $g_m$ adds 1.00~dB on NeRF-Synthetic.
In \emph{Raw} PSNR, $c$ (+1.35~dB) and $g_m$ (+1.07~dB) combine for a +2.22~dB gain on NeRF-Synthetic,
whereas $c$ provides most of the gain (+2.59~dB) on Synthetic4Relight.
Even when the global shift $c$ is also applied to the prefix (`Prefix + $c$'),
our post-prefix stages with $g_m$ still add 0.87~dB and 0.76~dB in \emph{Raw} PSNR (1.23~dB and 0.62~dB in \emph{Corr.}).
Moreover, \emph{Raw} PSNR exceeds every baseline across shading quantiles from 0.50 to 0.80 on NeRF-Synthetic and 0.50 to 0.95 on Synthetic4Relight,
and \emph{Corr.} varies by less than 0.1~dB within these ranges (supplementary material).

Table~\ref{tab:kde_meanshift_compare} compares clustering methods and sample domains for material extraction,
reporting the count of largest materials covering 95\% of labeled voxels.
\begin{table}[!t]
\centering
\caption{Material extraction on NeRF-Synthetic (means over scenes). $N_{95\%}$ is the number of largest materials covering 95\% of labeled voxels.}
\label{tab:kde_meanshift_compare}
\fontsize{7.5}{9}\selectfont
\setlength{\tabcolsep}{3pt}
\begin{tabular}{ll*{5}{c}}
\toprule
& & \multicolumn{3}{c}{Raw reflectance} & Corr. & \\
\cmidrule(lr){3-5}\cmidrule(lr){6-6}
Method & Samples & PSNR & SSIM & LPIPS & PSNR & $N_{95\%}$\\
\midrule
KDE & Rendered pixels & 23.28 & 0.934 & 0.075 & 26.64 & 16.5 \\
Mean shift & Rendered pixels & \textbf{23.57} & \textbf{0.937} & 0.076 & 26.70 & 5.2 \\
Mean shift & Surface voxels & 23.02 & 0.936 & 0.077 & 26.44 & 4.6 \\
\midrule
KDE (ours) & Surface voxels & 23.39 & \textbf{0.937} & \textbf{0.070} & \textbf{27.00} & 12.6 \\
\bottomrule
\end{tabular}
\end{table}

Running our KDE on rendered pixels instead of stored 3D surface voxels lowers \emph{Corr.} PSNR by 0.36~dB.
Replacing our per-feature KDE with the single-bandwidth mean shift of IntrinsicNeRF reduces \emph{Corr.} PSNR by 0.56~dB on surface voxels 
(and by at least 0.56~dB across all bandwidths in the supplementary material) and by 0.30~dB on rendered pixels.
With one bandwidth shared by brightness and color,
mean shift on Lego cannot merge track shadows into the yellow body while keeping the gray baseplate separate from its brown border at any tested bandwidth,
whereas our per-feature KDE achieves both (supplementary material).

\subsection{Training and Rendering Efficiency}
\label{subsec:efficiency}
Measured end-to-end across all four stages (including KDE and calibration),
IntrinsicGrid trains in 6.8, 3.7, and 8.9~minutes on average on NeRF-Synthetic, Synthetic4Relight, and LLFF, respectively,
which is 28 to 83 times faster than IntrinsicNeRF and 2 to 4 times faster than GS-IR and Lanvin \textit{et al.} (excluding their preprocessing).
IntrinsicGrid renders all intrinsic components jointly at about 30~FPS at $800\times800$ (24.9~FPS on LLFF at $1008\times756$),
over 100 times faster than IntrinsicNeRF, TensoIR, and Intrinsic PAPR,
while Gaussian splatting baselines render faster (42--45~FPS for GS-IR and 79.1~FPS for Lanvin \textit{et al.}).
Training uses 7--8~GiB of GPU memory on object scenes and 14--21~GiB on LLFF,
and trained grids occupy 1.1--1.2~GiB and 4.1~GiB on average.

\subsection{Scene Editing}
\label{subsec:editing_results}
\begin{figure*}[!t]
	\centering
	\includegraphics[width=\textwidth]{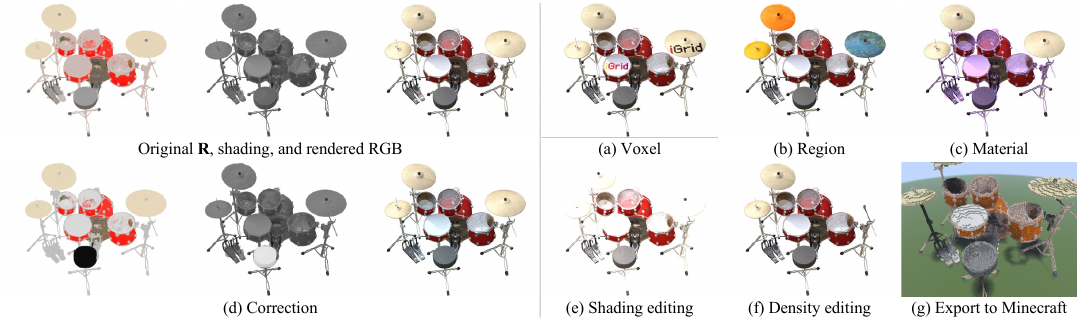}
	\caption{Editing Drums without retraining. (a)--(c) Recoloring selected voxels, a region, and a material (white and gray parts share chromaticity).
	(d) Correction moving seat darkness from shading into reflectance. (e) Shading scaling. (f) Density removal. (g) Reflectance-only voxel asset exported to and lit in Minecraft.}
	\label{fig:editing}
\end{figure*}
\begin{figure*}[!t]
	\centering
	\includegraphics[width=\textwidth]{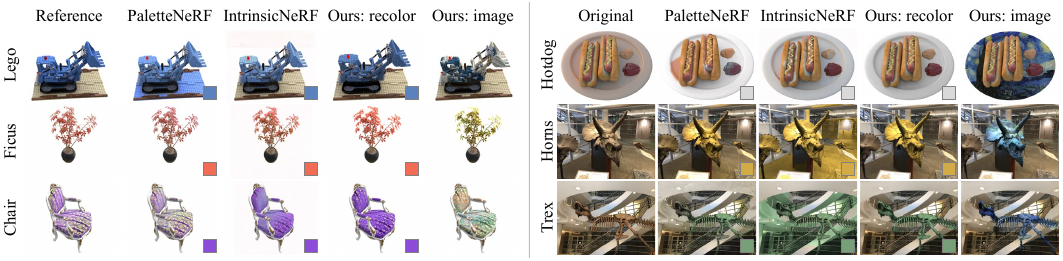}
	\caption{Recoloring and image mapping (last column). Left: NeRF-Synthetic with edited Blender references.
		Right: Hotdog (Synthetic4Relight), and Horns and Trex (LLFF). Squares show target colors. Paintings are by Hokusai, Monet, and Van Gogh.}
	\label{fig:editing_comparison}
\end{figure*}
Once trained, the grid is edited without retraining by writing new values to selected voxels, 3D regions, or entire materials,
and every rendered view shows the edit (Fig.~\ref{fig:editing}).
\emph{Recoloring} changes the reflectance of a selection and keeps its shading.
\emph{Image mapping} projects a 2D image from a chosen view onto selected voxels to set their reflectance.
Both edits preserve fine surface detail under the captured lighting because alignment moves intra-material relief and texture into shading.
\emph{Shading editing} scales shading globally or within a selection, and \emph{density editing} removes selected voxels.
Dropping captured shading and residuals on the explicit 3D grid lets us export occupied voxels as reflectance-only assets to games such as Minecraft, 
which apply their own dynamic lighting and shadows (Fig.~\ref{fig:editing}(g)).
These editing operations also fix local decomposition errors.
On Drums, where gray and white surfaces share chromaticity and merge during alignment,
selecting the seat region transfers its darkness from shading back into reflectance without altering rendered RGB (Fig.~\ref{fig:editing}(d)),
after which KDE materials can be re-extracted.
On Lego, recoloring a material of 0.93 million voxels takes 0.08~s, and re-extracting materials takes 2.6~s.
These times allow interactive use of our released editor,
whereas LAENeRF spends several minutes optimizing a module for each selected region~\cite{radl2024laenerf}.

Methods map target colors differently, so Fig.~\ref{fig:editing_comparison} compares spatial leakage against PaletteNeRF~\cite{kuang2023palettenerf} and IntrinsicNeRF.
Following LAENeRF~\cite{radl2024laenerf}, we compute the mean squared error between each method's recolored and unedited renderings outside the target region
(masks from Blender references or SAM~2~\cite{sam2}, dilated by 2 pixels) over all test views.
Averaged over the six scenes and converted to PSNR, this error is 44.1~dB for IntrinsicGrid, compared with 27.2~dB for PaletteNeRF and 27.9~dB for IntrinsicNeRF.
Rendered videos of the decompositions and edits are available on our project page.

\section{Discussion and Limitations}
\label{sec:discussion}
\begin{figure}[!t]
	\centering
	\includegraphics[width=\linewidth]{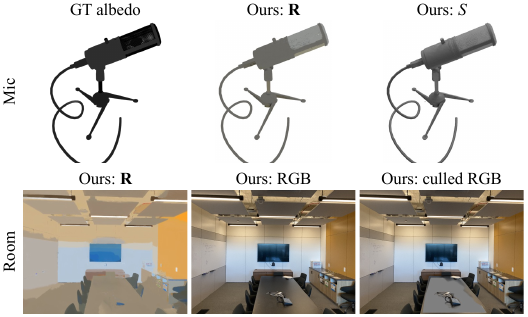}
	\caption{Failure cases. Top: near-gray Mic gives weak chromaticity cues.
		Bottom: on LLFF Room, reflections form hidden voxels inside the table, and removing them (\emph{culled RGB}) changes the table.}
	\label{fig:failure}
\end{figure}
IntrinsicGrid models appearance under captured illumination rather than recovering physical BRDFs and lighting.
This choice gives up relighting,
but storing captured lighting and shadows in scalar shading allows fast training on general scenes and realistic edits under the scene illumination.
Alignment also makes material colors piecewise constant.
Intra-material textures move into shading, which lowers perceptual albedo scores on textured surfaces but keeps fine detail during recoloring and image mapping.

Our priors rely on gray-shading chromaticity, so colored lighting tints reflectance,
and near-gray objects such as Mic offer weak cues for separating materials and setting global scale (Fig.~\ref{fig:failure}, top).
Surfaces sharing chromaticity across brightness levels, such as white drumheads and a dark gray seat, can also merge at $2H$ (Fig.~\ref{fig:editing}(c)).
Sharp static shadows, as on the original Lego scene, often come with subtle ambient color shifts.
Across them, the sub-quadratic penalty $\phi_R$ and prior-free fitting allow a reflectance step while keeping shading smooth.
With few intermediate-brightness voxels, the KDE isolates the shadow as its own material with little boundary calibration shift.
A single edit of this region then moves the shadow into shading (supplementary material, analogous to Fig.~\ref{fig:editing}(d)).

Decomposition quality also depends on voxel geometry, as geometry and appearance can compensate for each other.
On LLFF Room, tabletop reflections reconstruct as hidden interior voxels whose removal via density editing (\emph{culled RGB} in Fig.~\ref{fig:failure}, bottom) alters the rendered table.
On Chair, the white wood below the seat has nearly the same color as the background, and without foreground masks it is reconstructed as empty space (supplementary material).
Finite voxel size can couple surfaces closer than one voxel,
and explicit grids use more memory than compact neural fields.
Uniform neighbor priors also restrict IntrinsicGrid to bounded and forward-facing scenes,
as contracted background cells in unbounded $360^\circ$ grids~\cite{plenoxels,barron2022mipnerf360} grow with distance and span separate surfaces.

\section{Conclusion}
\label{sec:conclusion}
We presented IntrinsicGrid, which optimizes density, RGB reflectance, scalar shading, and a view-dependent residual on a sparse voxel grid from posed RGB images alone.
Combining 3D multi-view observed-color priors with per-feature KDE material extraction, alignment,
and boundary calibration resolves local and global scale ambiguities without neural networks or pretrained predictors.
IntrinsicGrid achieves the highest reflectance PSNR without ground-truth scale correction on NeRF-Synthetic and Synthetic4Relight,
stays highest on NeRF-Synthetic under a shared brightness rule, and trains in 3.7 to 8.9 minutes on average, 28 to 83 times faster than IntrinsicNeRF.
Once trained, the grid supports direct edits and local corrections across voxels, regions, and materials without retraining.

In future work, spatially varying or palette-based alignment targets could preserve intra-material albedo texture.
Extending scalar shading to low-frequency RGB lighting,
or combining our 3D chromaticity cues with multi-view priors such as MVID~\cite{mvid},
could separate colored illumination and sharp shadows.
Finally, distance-aware neighbor weights and compressed grids could reduce memory and support unbounded scenes.

\bibliographystyle{IEEEtran}
\bibliography{refs.bib}

\begin{thebibliography}{10}
\providecommand{\url}[1]{#1}
\csname url@samestyle\endcsname
\providecommand{\newblock}{\relax}
\providecommand{\bibinfo}[2]{#2}
\providecommand{\BIBentrySTDinterwordspacing}{\spaceskip=0pt\relax}
\providecommand{\BIBentryALTinterwordstretchfactor}{4}
\providecommand{\BIBentryALTinterwordspacing}{\spaceskip=\fontdimen2\font plus
\BIBentryALTinterwordstretchfactor\fontdimen3\font minus
  \fontdimen4\font\relax}
\providecommand{\BIBforeignlanguage}[2]{{%
\expandafter\ifx\csname l@#1\endcsname\relax
\typeout{** WARNING: IEEEtran.bst: No hyphenation pattern has been}%
\typeout{** loaded for the language `#1'. Using the pattern for}%
\typeout{** the default language instead.}%
\else
\language=\csname l@#1\endcsname
\fi
#2}}
\providecommand{\BIBdecl}{\relax}
\BIBdecl

\bibitem{intrinsicnerf}
W.~Ye \emph{et~al.}, ``{IntrinsicNeRF}: Learning intrinsic neural radiance
  fields for editable novel view synthesis,'' in \emph{Proc. IEEE/CVF Int.
  Conf. Comput. Vis. (ICCV)}, 2023, pp. 339--351.

\bibitem{intrinsicgs}
X.~Xing, K.~Groh, S.~Karaoglu, and T.~Gevers, ``{Intrinsic-GS}: Multi-view
  intrinsic image decomposition using {Gaussian} splatting and color-invariant
  priors,'' in \emph{Proc. Color Imag. Conf. (CIC)}, vol.~32, 2024, pp. 56--63.

\bibitem{intrinsic3dgs}
A.~Lanvin, J.~Hu, S.~Lucas, A.~Bousseau, and G.~Drettakis, ``Intrinsic
  decomposition and editing of {3D} {Gaussian} splats,'' \emph{Proc. ACM
  Comput. Graph. Interact. Tech.}, vol.~9, no.~1, May 2026, {Art.} no. 10.

\bibitem{intrinsicpapr}
A.~Moazeni, S.~Peng, Y.~Zhang, C.~Vashist, and K.~Li, ``{Intrinsic PAPR}:
  Tackling misattribution in {3D} intrinsic decomposition via proximity
  attention point rendering,'' in \emph{Proc. Eur. Conf. Comput. Vis. (ECCV)},
  2026, pp. 266--286.

\bibitem{mvid}
K.~Du, D.~Wang, W.~Li, Y.~Guan, and Z.~Wang, ``{MVID}: Feed-forward multi-view
  intrinsic image decomposition,'' in \emph{Proc. SIGGRAPH Asia Conf. Papers},
  2026, {Art.} no. 68.

\bibitem{wei2026intrinsicreal}
X.~Wei, Z.~Yan, Z.~Xiong, Y.~Hao, Y.~Qin, and X.~Han, ``{IntrinsicReal}:
  Adapting {IntrinsicAnything} from synthetic to real objects,'' \emph{IEEE
  Trans. Multimedia}, vol.~28, pp. 18\,269--18\,279, 2026.

\bibitem{nerf}
B.~Mildenhall, P.~P. Srinivasan, M.~Tancik, J.~T. Barron, R.~Ramamoorthi, and
  R.~Ng, ``{NeRF}: Representing scenes as neural radiance fields for view
  synthesis,'' in \emph{Proc. Eur. Conf. Comput. Vis. (ECCV)}, 2020, pp.
  405--421.

\bibitem{llff}
B.~Mildenhall \emph{et~al.}, ``Local light field fusion: Practical view
  synthesis with prescriptive sampling guidelines,'' \emph{ACM Trans. Graph.},
  vol.~38, no.~4, Jul. 2019, {Art.} no. 29.

\bibitem{careaga2023ordinal}
C.~Careaga and Y.~Aksoy, ``Intrinsic image decomposition via ordinal shading,''
  \emph{ACM Trans. Graph.}, vol.~43, no.~1, Feb. 2024, {Art.} no. 12.

\bibitem{intrinsicdiffusion}
J.~Luo \emph{et~al.}, ``{IntrinsicDiffusion}: Joint intrinsic layers from
  latent diffusion models,'' in \emph{Proc. ACM SIGGRAPH Conf. Papers}, 2024,
  {Art.} no. 74.

\bibitem{plenoxels}
S.~Fridovich-Keil, A.~Yu, M.~Tancik, Q.~Chen, B.~Recht, and A.~Kanazawa,
  ``Plenoxels: Radiance fields without neural networks,'' in \emph{Proc.
  IEEE/CVF Conf. Comput. Vis. Pattern Recognit. (CVPR)}, 2022, pp. 5491--5500.

\bibitem{liveintrinsic}
A.~Meka, M.~Zollh{\"o}fer, C.~Richardt, and C.~Theobalt, ``Live intrinsic
  video,'' \emph{ACM Trans. Graph.}, vol.~35, no.~4, Jul. 2016, {Art.} no. 109.

\bibitem{garces2012clustering}
E.~Garces, A.~Munoz, J.~Lopez-Moreno, and D.~Gutierrez, ``Intrinsic images by
  clustering,'' \emph{Comput. Graph. Forum}, vol.~31, no.~4, pp. 1415--1424,
  Jun. 2012.

\bibitem{intrinsicgrid_icassp}
Z.~Zhang and F.~Ino, ``{IntrinsicGrid}: Grid-based intrinsic decomposition for
  fast {3D} scene reconstruction,'' in \emph{Proc. IEEE Int. Conf. Acoust.
  Speech Signal Process. (ICASSP)}, 2026, pp. 9132--9136.

\bibitem{shen2008intrinsic}
L.~Shen, P.~Tan, and S.~Lin, ``Intrinsic image decomposition with non-local
  texture cues,'' in \emph{Proc. IEEE Conf. Comput. Vis. Pattern Recognit.
  (CVPR)}, 2008, pp. 1--7.

\bibitem{bell2014intrinsic}
S.~Bell, K.~Bala, and N.~Snavely, ``Intrinsic images in the wild,'' \emph{ACM
  Trans. Graph.}, vol.~33, no.~4, Jul. 2014, {Art.} no. 159.

\bibitem{colorfulshading}
C.~Careaga and Y.~Aksoy, ``Colorful diffuse intrinsic image decomposition in
  the wild,'' \emph{ACM Trans. Graph.}, vol.~43, no.~6, Dec. 2024, {Art.} no.
  178.

\bibitem{nerfactor}
X.~Zhang, P.~P. Srinivasan, B.~Deng, P.~Debevec, W.~T. Freeman, and J.~T.
  Barron, ``{NeRFactor}: Neural factorization of shape and reflectance under an
  unknown illumination,'' \emph{ACM Trans. Graph.}, vol.~40, no.~6, Dec. 2021,
  {Art.} no. 237.

\bibitem{invrender}
Y.~Zhang, J.~Sun, X.~He, H.~Fu, R.~Jia, and X.~Zhou, ``Modeling indirect
  illumination for inverse rendering,'' in \emph{Proc. IEEE/CVF Conf. Comput.
  Vis. Pattern Recognit. (CVPR)}, 2022, pp. 18\,622--18\,631.

\bibitem{tensoir}
H.~Jin \emph{et~al.}, ``{TensoIR}: Tensorial inverse rendering,'' in
  \emph{Proc. IEEE/CVF Conf. Comput. Vis. Pattern Recognit. (CVPR)}, 2023, pp.
  165--174.

\bibitem{gsir}
Z.~Liang, Q.~Zhang, Y.~Feng, Y.~Shan, and K.~Jia, ``{GS-IR}: {3D} {Gaussian}
  splatting for inverse rendering,'' in \emph{Proc. IEEE/CVF Conf. Comput. Vis.
  Pattern Recognit. (CVPR)}, 2024, pp. 21\,644--21\,653.

\bibitem{univoxel}
S.~Wu, S.~Tang, G.~Lu, J.~Liu, and W.~Pei, ``{UniVoxel}: Fast inverse rendering
  by unified voxelization of scene representation,'' in \emph{Proc. Eur. Conf.
  Comput. Vis. (ECCV)}, 2024, pp. 360--376.

\bibitem{diffusionrenderer}
R.~Liang \emph{et~al.}, ``{DiffusionRenderer}: Neural inverse and forward
  rendering with video diffusion models,'' in \emph{Proc. IEEE/CVF Conf.
  Comput. Vis. Pattern Recognit. (CVPR)}, 2025, pp. 26\,069--26\,080.

\bibitem{muller2022instant}
T.~M{\"u}ller, A.~Evans, C.~Schied, and A.~Keller, ``Instant neural graphics
  primitives with a multiresolution hash encoding,'' \emph{ACM Trans. Graph.},
  vol.~41, no.~4, Jul. 2022, {Art.} no. 102.

\bibitem{chen2025atmnerf}
Y.~Chen, L.~Zhang, S.~Zhao, and Y.~Zhou, ``{ATM-NeRF}: Accelerating training
  for {NeRF} rendering on mobile devices via geometric regularization,''
  \emph{IEEE Trans. Multimedia}, vol.~27, pp. 3279--3293, 2025.

\bibitem{kerbl20233d}
B.~Kerbl, G.~Kopanas, T.~Leimkuehler, and G.~Drettakis, ``{3D} {Gaussian}
  splatting for real-time radiance field rendering,'' \emph{ACM Trans. Graph.},
  vol.~42, no.~4, Aug. 2023, {Art.} no. 139.

\bibitem{freitas2026visibility}
D.~R. Freitas, I.~Tabus, and C.~Guillemot, ``Visibility-based geometry pruning
  of neural plenoptic scene representations,'' \emph{IEEE Trans. Multimedia},
  vol.~28, pp. 1--16, 2026.

\bibitem{kuang2023palettenerf}
Z.~Kuang, F.~Luan, S.~Bi, Z.~Shu, G.~Wetzstein, and K.~Sunkavalli,
  ``{PaletteNeRF}: Palette-based appearance editing of neural radiance
  fields,'' in \emph{Proc. IEEE/CVF Conf. Comput. Vis. Pattern Recognit.
  (CVPR)}, 2023, pp. 20\,691--20\,700.

\bibitem{zhang2022blind}
Q.~Zhang, Y.~Nie, L.~Zhu, C.~Xiao, and W.-S. Zheng, ``A blind color separation
  model for faithful palette-based image recoloring,'' \emph{IEEE Trans.
  Multimedia}, vol.~24, pp. 1545--1557, 2022.

\bibitem{luo2025trame}
C.~Luo \emph{et~al.}, ``{TrAME}: Trajectory-anchored multi-view editing for
  text-guided {3D} {Gaussian} manipulation,'' \emph{IEEE Trans. Multimedia},
  vol.~27, pp. 2886--2898, 2025.

\bibitem{hasssan2026dcsharp}
A.~Hasssan, J.~Meng, Y.~Xiangli, and J.-S. Seo, ``{DCSHARP}: {3D} {Gaussian}
  splatting with direction cosine spherical harmonics and shape-aware
  pruning,'' in \emph{Proc. IEEE/CVF Winter Conf. Appl. Comput. Vis. (WACV)},
  2026, pp. 3628--3637.

\bibitem{barron2022mipnerf360}
J.~T. Barron, B.~Mildenhall, D.~Verbin, P.~P. Srinivasan, and P.~Hedman,
  ``{Mip-NeRF 360}: Unbounded anti-aliased neural radiance fields,'' in
  \emph{Proc. IEEE/CVF Conf. Comput. Vis. Pattern Recognit. (CVPR)}, 2022, pp.
  5460--5469.

\bibitem{scott1992multivariate}
D.~W. Scott, \emph{Multivariate Density Estimation: Theory, Practice, and
  Visualization}.\hskip 1em plus 0.5em minus 0.4em\relax New York, NY, USA:
  Wiley, 1992.

\bibitem{land1971lightness}
E.~H. Land and J.~J. McCann, ``Lightness and {Retinex} theory,'' \emph{J. Opt.
  Soc. Amer.}, vol.~61, no.~1, pp. 1--11, Jan. 1971.

\bibitem{colmap}
J.~L. Sch{\"o}nberger and J.-M. Frahm, ``Structure-from-motion revisited,'' in
  \emph{Proc. IEEE Conf. Comput. Vis. Pattern Recognit. (CVPR)}, 2016, pp.
  4104--4113.

\bibitem{sam2}
N.~Ravi \emph{et~al.}, ``{SAM 2}: Segment anything in images and videos,'' in
  \emph{Proc. Int. Conf. Learn. Represent. (ICLR)}, 2025.

\bibitem{ssim}
Z.~Wang, A.~C. Bovik, H.~R. Sheikh, and E.~P. Simoncelli, ``Image quality
  assessment: From error visibility to structural similarity,'' \emph{IEEE
  Trans. Image Process.}, vol.~13, no.~4, pp. 600--612, Apr. 2004.

\bibitem{lpips}
R.~Zhang, P.~Isola, A.~A. Efros, E.~Shechtman, and O.~Wang, ``The unreasonable
  effectiveness of deep features as a perceptual metric,'' in \emph{Proc.
  IEEE/CVF Conf. Comput. Vis. Pattern Recognit. (CVPR)}, 2018, pp. 586--595.

\bibitem{radl2024laenerf}
L.~Radl, M.~Steiner, A.~Kurz, and M.~Steinberger, ``{LAENeRF}: Local appearance
  editing for neural radiance fields,'' in \emph{Proc. IEEE/CVF Conf. Comput.
  Vis. Pattern Recognit. (CVPR)}, 2024, pp. 4969--4978.

\end{thebibliography}

\clearpage
\renewcommand{\dbltopfraction}{0.95}
\setcounter{dbltopnumber}{3}
\setcounter{topnumber}{3}
\setcounter{totalnumber}{6}
\renewcommand{\topfraction}{0.95}
\renewcommand{\textfraction}{0.05}
\renewcommand{\floatpagefraction}{0.8}
\renewcommand{\dblfloatpagefraction}{0.8}
\section*{Supplementary Material}
The following appendices contain the supplementary material referenced in the main text.

\setcounter{section}{0}
\renewcommand{\thesection}{\Alph{section}}
\section{Evaluation Protocol}
\label{sec:supp_evaluator}
\textit{Images and references.}
One script scores the exports of all methods.
Rendered RGB is scored in display sRGB.
NeRF-Synthetic RGBA images are composited onto a white background in sRGB.
Synthetic4Relight linear EXR images are clipped to $[0,1]$,
encoded with the standard sRGB transfer curve, and composited using the dataset mask.
Training images follow the same preparation.
Both object benchmarks use 100 training views (200 for Synthetic4Relight Chair) and 200 test views.
The albedo reference $\mathbf A^{\mathrm{lin}}$ is stored in linear space on NeRF-Synthetic and decoded with gamma $2.2$ on Synthetic4Relight.
Each method provides a linear reflectance $\widehat{\mathbf R}^{\mathrm{lin}}$.
IntrinsicGrid stores reflectance in display sRGB space,
so we divide its rendered reflectance $\widehat{\mathbf R}$ (Section~\ref{subsec:material_alignment}) by the rendered opacity $\sum_i w_i$
and linearize the result with the inverse sRGB curve.
Predictions and references are composited onto white in linear space as
\begin{align}
\mathbf{P}^{\mathrm{lin}}&=\alpha\,\widehat{\mathbf R}^{\mathrm{lin}}+(1-\alpha)\mathbf 1,\\
\mathbf{G}^{\mathrm{lin}}&=\alpha_G\,\mathbf A^{\mathrm{lin}}+(1-\alpha_G)\mathbf 1,
\end{align}
where $\alpha$ is the alpha channel of the ground-truth test image, $\alpha_G$ is that of the albedo reference, and $\mathbf 1$ is white.
Scoring compares $\mathbf P=\operatorname{sRGB}(\mathbf P^{\mathrm{lin}})$ with $\mathbf G=\operatorname{sRGB}(\mathbf G^{\mathrm{lin}})$,
where $\operatorname{sRGB}(x)=12.92x$ for $x\le0.0031308$ and $1.055x^{1/2.4}-0.055$ otherwise, applied per channel after clipping to $[0,1]$.
The Ship water has a black albedo reference,
so its pixels are set to white in both $\mathbf{P}$ and $\mathbf{G}$ and excluded from the scale fits.

\textit{Corrections.}
We fit ground-truth scale factors on the 20 test views $0,10,\ldots,190$ and evaluate all reflectance settings (\emph{Raw}, \emph{Rule}, \emph{Scalar}, and \emph{Corr.}) on the remaining 180 test views.
Following NeRFactor, \emph{Corr.} fits one multiplier $k_c$ per RGB channel by linear least squares:
\begin{equation}
k_c=\frac{\sum_{p\in\Omega_{\mathrm{cal}}}G^{\mathrm{lin}}_{p,c}P^{\mathrm{lin}}_{p,c}}{\sum_{p\in\Omega_{\mathrm{cal}}}\big(P^{\mathrm{lin}}_{p,c}\big)^2},
\end{equation}
where $P^{\mathrm{lin}}_{p,c}$ and $G^{\mathrm{lin}}_{p,c}$ are channel $c$ of $\mathbf P^{\mathrm{lin}}$ and $\mathbf G^{\mathrm{lin}}$ at pixel $p$,
and $\Omega_{\mathrm{cal}}$ contains foreground pixels with $\alpha>0.9$ in the 20 fitting views.
\emph{Corr.} then multiplies channel $c$ of $\widehat{\mathbf R}^{\mathrm{lin}}$ by $k_c$,
and \emph{Scalar} fits one multiplier shared by all three channels in the same way.
TensoIR instead takes the per-channel median ratio over 20 test views and includes those views in scoring.
Our least-squares fit avoids a failure case on Air\_baloons,
where over half of the reference pixels have zero green albedo and a median ratio zeroes out the green channel of every method.

\begin{figure}[!t]
	\centering
	\includegraphics[width=0.9\linewidth]{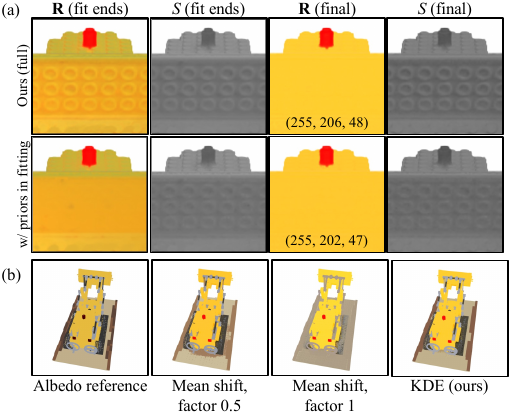}
	\caption{Ablations on Lego.
		(a) Reflectance (R) and shading (S) of the full model and of the variant that keeps local priors in fitting,
		shown at the end of fitting and after full training.
		Dropping local priors in fitting moves darkening at studs and creases into shading before alignment.
		(b) Albedo reference and materials of surface voxels from mean shift at the bandwidth factors 0.5 and 1 of Table~\ref{tab:supp_meanshift_sweep} and from our per-feature KDE.}
	\label{fig:supp_lego}
\end{figure}
\begin{figure*}[!tbp]
	\centering
	\includegraphics[width=\textwidth]{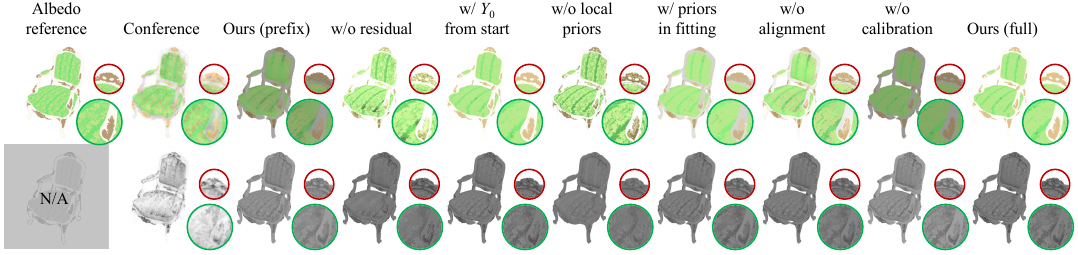}
	\caption{Reflectance (top) and shading (bottom) of the conference version, the prefix model,
			 the ablation variants of Tables~\ref{tab:ablations} and~\ref{tab:calibration}, and the full model on NeRF-Synthetic Chair.
			 The white frame is barely visible against the white background, and part of it below the seat is reconstructed as empty space (Section~\ref{sec:discussion}).}
	\label{fig:supp_ablation}
\end{figure*}
\begin{table}[!t]
\centering
\caption{Mean shift of surface voxels on NeRF-Synthetic (means over scenes). The bandwidth is a factor of the one estimated from the features, and IntrinsicNeRF uses 0.5. $N_{95\%}$ is the number of largest materials covering 95\% of labeled voxels.}
\label{tab:supp_meanshift_sweep}
\footnotesize
\setlength{\tabcolsep}{4pt}
\begin{tabular}{lccc}
\toprule
Method & Raw PSNR & Corr. PSNR & $N_{95\%}$\\
\midrule
Mean shift, factor 0.125 & 23.14 & 25.91 & 142.4 \\
Mean shift, factor 0.25 & 23.30 & 26.42 & 21.6 \\
Mean shift, factor 0.5 & 23.02 & 26.44 & 4.6 \\
Mean shift, factor 1 & 21.45 & 25.46 & 1.6 \\
Mean shift, factor 2 & 19.92 & 24.63 & 1.0 \\
\midrule
KDE (ours) & 23.39 & 27.00 & 12.6 \\
\bottomrule
\end{tabular}
\end{table}

\begin{table*}[!tbp]
\centering
\caption{Per-scene reflectance PSNR on the object datasets, raw/corrected. Bold marks the best of each kind per column. --: not run.}
\label{tab:supp_objects_refl}
\scriptsize
\setlength{\tabcolsep}{1.1pt}
\begin{tabular}{l*{13}{c}}
\toprule
& \multicolumn{8}{c}{NeRF-Synthetic} & \multicolumn{5}{c}{Synthetic4Relight}\\
\cmidrule(lr){2-9}\cmidrule(lr){10-14}
Method & Chair & Drums & Ficus & Lego & Materials & Mic & Ship & Mean & Air\_baloons & Chair & Hotdog & Jugs & Mean\\
\midrule
Conference & 22.99/24.39 & 19.17/19.42 & 19.13/30.46 & 18.68/19.15 & 19.54/22.28 & 13.72/32.83 & 14.20/23.21 & 18.20/24.53 & -- & -- & -- & -- & -- \\
\cmidrule{1-14}
Ordinal Shading & 18.26/24.65 & 16.25/16.44 & \textbf{24.70}/\textbf{31.11} & 22.04/22.52 & 15.84/19.73 & \textbf{25.32}/30.60 & \textbf{24.73}/24.86 & 21.02/24.27 & 21.40/22.93 & 19.38/28.21 & 23.57/27.29 & \textbf{30.28}/31.27 & 23.66/27.42 \\
Colorful Diffuse & 21.20/24.87 & 18.92/19.08 & 19.58/29.35 & 21.57/21.66 & 18.65/20.99 & 20.68/31.64 & 18.45/23.96 & 19.86/24.51 & 21.69/24.78 & 24.52/27.66 & 22.49/27.61 & 24.83/28.27 & 23.38/27.08 \\
IntrinsicDiffusion & 19.86/24.60 & 19.40/21.27 & 22.46/30.29 & 21.19/23.20 & 20.95/23.81 & 19.71/30.58 & 23.32/25.71 & 20.98/25.64 & 18.45/19.70 & 24.36/29.28 & 21.29/25.83 & 27.04/31.71 & 22.79/26.63 \\
\cmidrule{1-14}
TensoIR & 14.12/23.33 & 20.68/\textbf{23.11} & 24.13/29.85 & 23.45/23.89 & 15.06/18.58 & 25.30/28.78 & 24.69/\textbf{28.27} & 21.06/25.12 & 22.74/\textbf{30.47} & 22.95/\textbf{33.78} & 17.53/28.26 & 28.99/32.09 & 23.05/\textbf{31.15} \\
GS-IR & 16.14/23.41 & 19.94/20.62 & 24.12/30.61 & 21.01/21.54 & 18.92/19.54 & 22.13/29.96 & 21.95/25.16 & 20.60/24.41 & \textbf{22.78}/24.23 & 24.28/29.11 & 22.19/25.58 & 23.71/32.78 & 23.24/27.93 \\
\cmidrule{1-14}
IntrinsicNeRF & 23.13/24.23 & 19.93/20.04 & 24.46/30.30 & 21.04/21.08 & 22.30/22.80 & 19.41/\textbf{33.24} & 20.71/25.05 & 21.57/25.25 & 21.25/22.65 & 24.42/26.37 & 23.88/\textbf{29.51} & 24.43/31.22 & 23.49/27.44 \\
Intrinsic PAPR & 25.35/25.27 & 16.59/16.03 & 15.98/27.96 & 18.81/21.29 & 20.78/20.97 & 17.59/31.31 & 14.65/22.50 & 18.54/23.62 & 19.97/22.92 & \textbf{26.42}/27.85 & 16.80/23.08 & 26.27/31.30 & 22.36/26.29 \\
\midrule
Ours (prefix) & 18.17/24.55 & 20.05/20.89 & 23.74/30.05 & 22.63/24.33 & 21.93/\textbf{23.93} & 20.54/31.37 & 21.46/24.74 & 21.22/25.70 & 20.58/20.00 & 24.24/29.03 & 20.22/27.19 & 25.05/32.33 & 22.52/27.14 \\
Ours (full) & \textbf{29.60}/\textbf{29.65} & \textbf{21.88}/22.27 & 23.03/30.52 & \textbf{25.72}/\textbf{26.53} & \textbf{23.42}/23.64 & 19.37/31.55 & 20.72/24.82 & \textbf{23.39}/\textbf{27.00} & 22.11/21.52 & 25.12/28.18 & \textbf{25.20}/28.53 & 29.03/\textbf{32.89} & \textbf{25.37}/27.78 \\
\bottomrule
\end{tabular}
\end{table*}

\begin{table*}[!tbp]
\centering
\caption{Per-scene novel view synthesis PSNR and training time (Train, minutes). Top: object datasets ($800\times800$). Bottom: LLFF ($1008\times756$), whose mean SSIM, LPIPS, and FPS are in Table~\ref{tab:llff}. Bold marks the best value per column. --: not run.}
\label{tab:supp_nvs}
\scriptsize
\setlength{\tabcolsep}{2.2pt}
\begin{tabular}{ll*{13}{c}}
\toprule
& & \multicolumn{8}{c}{NeRF-Synthetic} & \multicolumn{5}{c}{Synthetic4Relight}\\
\cmidrule(lr){3-10}\cmidrule(lr){11-15}
& Method & Chair & Drums & Ficus & Lego & Materials & Mic & Ship & Mean & Air\_baloons & Chair & Hotdog & Jugs & Mean\\
\midrule
PSNR & Conference & 28.67 & 25.12 & 27.69 & 28.54 & 28.27 & 29.46 & 24.51 & 27.47 & -- & -- & -- & -- & -- \\
 & TensoIR & 30.99 & 26.17 & 29.64 & 33.13 & 28.27 & 31.90 & 24.71 & 29.26 & 34.25 & 37.14 & 36.06 & 38.41 & 36.46 \\
 & GS-IR & 30.87 & 26.48 & 31.60 & 33.13 & 28.28 & 32.74 & 25.82 & 29.85 & 35.37 & \textbf{37.62} & 36.69 & 39.46 & 37.28 \\
 & IntrinsicNeRF & 29.58 & 25.86 & 28.99 & 31.34 & 30.04 & 30.86 & 26.06 & 28.96 & 32.48 & 34.81 & \textbf{36.94} & 37.73 & 35.49 \\
 & Intrinsic PAPR & \textbf{34.47} & 27.36 & 30.92 & 33.42 & 31.01 & \textbf{34.49} & \textbf{28.67} & \textbf{31.48} & 32.77 & 35.16 & 35.34 & 35.93 & 34.80 \\
 & Ours (prefix) & 33.86 & 27.51 & 31.89 & 34.11 & 30.89 & 34.08 & 25.98 & 31.19 & 35.67 & 36.29 & 36.27 & 39.27 & 36.87 \\
 & Ours (full) & 34.46 & \textbf{27.62} & \textbf{32.09} & \textbf{34.36} & \textbf{31.12} & 34.41 & 25.99 & 31.44 & \textbf{36.30} & 37.28 & 36.78 & \textbf{40.08} & \textbf{37.61} \\
\midrule
Train & Conference & 214.2 & 212.2 & 200.8 & 239.2 & 208.8 & 191.0 & 326.6 & 227.5 & -- & -- & -- & -- & -- \\
 & TensoIR & 116.7 & 109.4 & 108.5 & 136.9 & 138.4 & 107.0 & 155.0 & 124.6 & 121.8 & 118.9 & 135.2 & 132.8 & 127.2 \\
 & GS-IR & 23.1 & 16.2 & 15.3 & 21.3 & 15.9 & 14.8 & 31.6 & 19.7 & 17.1 & 17.2 & 16.9 & 14.5 & 16.4 \\
 & IntrinsicNeRF & 376.2 & 357.5 & 389.7 & 328.3 & 335.6 & 304.3 & 311.3 & 343.2 & 312.1 & 323.5 & 301.6 & 300.1 & 309.3 \\
 & Intrinsic PAPR & 1978.7 & 1968.0 & 1906.1 & 1962.5 & 2017.3 & 2050.0 & 2021.3 & 1986.3 & 1959.2 & 2023.3 & 2033.4 & 1935.0 & 1987.7 \\
 & Ours (prefix) & \textbf{4.3} & \textbf{4.4} & \textbf{4.3} & \textbf{4.9} & \textbf{4.8} & \textbf{4.0} & \textbf{6.3} & \textbf{4.7} & \textbf{1.6} & \textbf{1.6} & \textbf{1.5} & \textbf{1.2} & \textbf{1.5} \\
 & Ours (full) & 6.1 & 6.3 & 6.1 & 7.1 & 7.0 & 5.7 & 9.3 & 6.8 & 4.3 & 3.7 & 3.8 & 3.2 & 3.7 \\
\bottomrule
\end{tabular}
\par\vspace{1pt}\parbox{\textwidth}{\scriptsize FPS on NeRF-Synthetic/Synthetic4Relight: Conference 0.20/--, TensoIR 0.190/0.211, GS-IR 42.5/44.7, IntrinsicNeRF 0.105/0.106, Intrinsic PAPR 0.183/0.177, Ours (prefix) 29.3/28.5, Ours (full) 30.1/29.3.}
\par\vspace{4pt}
\setlength{\tabcolsep}{3pt}
\begin{tabular}{ll*{9}{c}}
\toprule
& Method & Fern & Flower & Fortress & Horns & Leaves & Orchids & Room & Trex & Mean\\
\midrule
PSNR & IntrinsicNeRF & 24.50 & 26.55 & 29.90 & 25.95 & 20.42 & \textbf{20.34} & \textbf{30.35} & 25.36 & 25.42 \\
 & Lanvin \textit{et al.} & 22.25 & 21.95 & 26.43 & 24.74 & 14.47 & 17.47 & 24.54 & 23.57 & 21.93 \\
 & Ours (prefix) & \textbf{25.18} & 27.49 & 30.36 & 27.22 & \textbf{21.37} & 20.22 & 30.04 & 26.19 & 26.01 \\
 & Ours (full) & 25.04 & \textbf{27.55} & \textbf{30.47} & \textbf{27.47} & 21.36 & 20.01 & 30.27 & \textbf{26.45} & \textbf{26.08} \\
\midrule
Train & IntrinsicNeRF & 222.5 & 266.6 & 255.6 & 267.7 & 243.2 & 241.7 & 250.8 & 251.4 & 249.9 \\
 & Lanvin \textit{et al.} & 15.2 & 23.0 & 15.2 & 19.9 & 15.8 & 15.1 & 14.8 & 15.0 & 16.8 \\
 & Ours (prefix) & \textbf{5.7} & \textbf{6.0} & \textbf{7.1} & \textbf{8.2} & \textbf{5.0} & \textbf{7.8} & \textbf{7.3} & \textbf{6.8} & \textbf{6.7} \\
 & Ours (full) & 7.7 & 7.9 & 9.4 & 10.9 & 6.6 & 10.5 & 9.7 & 9.0 & 8.9 \\
\bottomrule
\end{tabular}
\end{table*}

\begin{figure*}[!tb]
	\centering
	\includegraphics[width=0.72\textwidth]{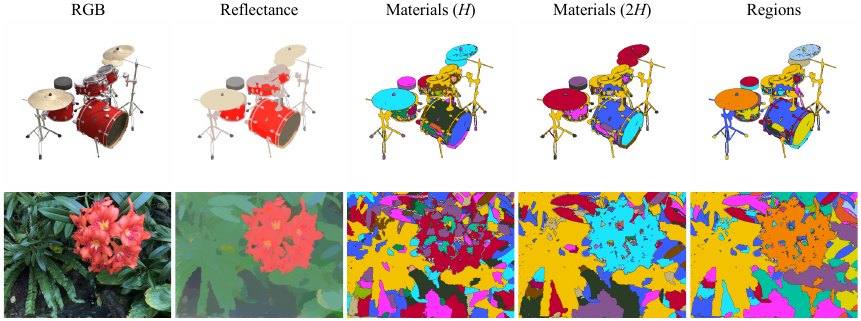}
	\caption{Extracted materials at bandwidths $H$ and $2H$
			 (with $2H$ used for alignment and calibration) and the connected 3D regions at $2H$.
			 Top: NeRF-Synthetic Drums. Bottom: LLFF Flower.}
	\label{fig:supp_materials}
\end{figure*}
\begin{figure*}[!tb]
	\centering
	\includegraphics[width=\textwidth]{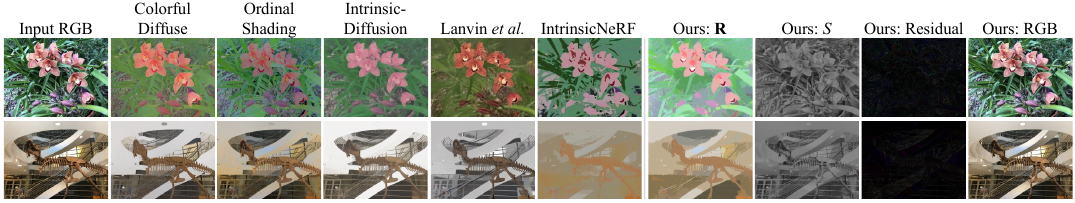}
	\caption{Decomposition on real LLFF scenes.
			 Left: input view and baseline reflectance. Right: reflectance (R), shading (S), residual, and rendered RGB of IntrinsicGrid.}
	\label{fig:supp_llff_decomp}
\end{figure*}
\begin{table*}[!tb]
\centering
\caption{Per-scene reflectance PSNR. Top: parts of the calibration of IntrinsicGrid applied to the same trained models. Bottom: all methods after the shared brightness rule. Bold marks the best value per column in each block.}
\label{tab:supp_calibration}
\scriptsize
\setlength{\tabcolsep}{2.6pt}
\begin{tabular}{l*{13}{c}}
\toprule
& \multicolumn{8}{c}{NeRF-Synthetic} & \multicolumn{5}{c}{Synthetic4Relight}\\
\cmidrule(lr){2-9}\cmidrule(lr){10-14}
Method & Chair & Drums & Ficus & Lego & Materials & Mic & Ship & Mean & Air\_baloons & Chair & Hotdog & Jugs & Mean\\
\midrule
Prefix & 18.17 & 20.05 & 23.74 & 22.63 & 21.93 & 20.54 & \textbf{21.46} & 21.22 & 20.58 & 24.24 & 20.22 & 25.05 & 22.52 \\
Prefix + $c$ & 24.06 & 21.43 & 24.11 & 24.22 & 23.08 & 20.40 & 20.36 & 22.52 & 20.58 & 25.17 & 23.13 & \textbf{29.56} & 24.61 \\
Full w/o calibration & 18.12 & 20.11 & 24.11 & 22.14 & 21.31 & 21.03 & 21.34 & 21.17 & 20.75 & 24.04 & 20.05 & 25.28 & 22.53 \\
Full + $c$ & 25.49 & 21.55 & 23.25 & 24.35 & \textbf{23.72} & 19.43 & 19.88 & 22.52 & 20.78 & \textbf{25.58} & 25.08 & 29.02 & 25.12 \\
Full + $g_m$ & 20.03 & 21.11 & \textbf{25.31} & 24.47 & 22.07 & \textbf{21.29} & 21.37 & 22.24 & 21.68 & 23.66 & 20.42 & 25.45 & 22.80 \\
Full + $c$ + $g_m$ (ours) & \textbf{29.60} & \textbf{21.88} & 23.03 & \textbf{25.72} & 23.42 & 19.37 & 20.72 & \textbf{23.39} & \textbf{22.11} & 25.12 & \textbf{25.20} & 29.03 & \textbf{25.37} \\
\midrule
Ordinal Shading & 27.04 & 18.42 & 23.84 & 22.45 & 21.01 & 19.59 & 22.37 & 22.10 & 21.66 & 26.05 & 22.44 & 28.28 & 24.61 \\
Colorful Diffuse & 26.24 & 19.07 & 22.90 & 21.61 & 21.30 & 18.79 & 21.74 & 21.66 & 22.89 & 25.52 & 22.00 & 25.61 & 24.01 \\
IntrinsicDiffusion & 24.41 & 21.31 & 24.23 & 23.13 & \textbf{23.73} & 19.63 & 22.90 & 22.76 & 18.46 & 26.09 & 20.86 & 27.35 & 23.19 \\
TensoIR & 18.98 & \textbf{23.14} & 21.91 & 23.65 & 20.22 & 18.38 & 23.60 & 21.41 & \textbf{28.57} & \textbf{32.39} & \textbf{24.47} & 27.25 & \textbf{28.17} \\
GS-IR & 24.43 & 20.70 & \textbf{25.81} & 21.03 & 19.83 & 19.49 & 22.27 & 21.94 & 23.69 & 23.02 & 21.19 & \textbf{30.39} & 24.57 \\
IntrinsicNeRF & 23.81 & 20.02 & 23.41 & 20.97 & 22.78 & 19.58 & 22.43 & 21.86 & 22.26 & 23.98 & 23.08 & 27.54 & 24.22 \\
Intrinsic PAPR & 25.76 & 17.44 & 22.89 & 22.15 & 21.30 & 20.10 & 18.61 & 21.18 & 21.37 & 26.53 & 22.98 & 27.77 & 24.66 \\
Ours w/o calibration & 25.36 & 21.38 & 23.73 & 24.85 & 23.45 & 20.11 & 23.77 & 23.24 & 20.79 & 25.17 & 23.82 & 29.57 & 24.84 \\
Ours (full) & \textbf{29.64} & 22.23 & 23.89 & \textbf{26.61} & 23.13 & \textbf{20.14} & \textbf{23.92} & \textbf{24.22} & 21.96 & 24.73 & 23.91 & 29.57 & 25.04 \\
\bottomrule
\end{tabular}
\end{table*}

\textit{Brightness rule.}
The reference-free \emph{Rule} setting scales the reflectance of each method by one scene-level factor $k$.
For pixel $p$ with sRGB color prediction $\mathbf C_p$ (or the ground-truth test image for single-image baselines) and sRGB reflectance $\mathbf R_p$,
pixel shading is estimated as
\begin{equation}
S_p=\frac{\operatorname{mean}_c C_{p,c}}{\operatorname{mean}_c R_{p,c}},
\end{equation}
where $C_{p,c}$ and $R_{p,c}$ are channel $c$ of $\mathbf C_p$ and $\mathbf R_p$.
The factor $k$ is the 75\% quantile of $S_p$ over all foreground pixels ($\alpha>0.9$ and $\operatorname{mean}_c R_{p,c}>1/255$, excluding Ship water) across the 200 test views,
and \emph{Rule} scores $k\mathbf R_p$.

\textit{Metrics and timing.}
PSNR uses peak value $1$, SSIM uses an $11\times11$ Gaussian window ($\sigma=1.5$, $K_1=0.01$, $K_2=0.03$), and LPIPS uses v0.1 VGG features.
GS-IR renders on black, and we composite its RGB onto white with $\alpha$.
Dataset averages weight all scenes equally.
Reported training times exclude external preprocessing,
such as sampling albedo hypotheses with the cIMLE prior of Intrinsic PAPR (19 to 40~min per scene) and
predicting video albedo and depth with DiffusionRenderer and Depth Anything V2 in Lanvin \textit{et al.} (2.5 to 3.3~min per scene).
For Lanvin \textit{et al.}, we enable its sRGB input conversion.
Training time runs from the first iteration to the final calibrated model (with KDE and calibration for IntrinsicGrid) and
excludes kernel compilation, data loading, and evaluation.
FPS is the inverse of the mean time to render all intrinsic layers of a test view after three warm-up views.

\section{Method Details}
\textit{Hyperparameters.}
The voxel grid grows from $128^3$ via $256^3$ to $512^3$ on object scenes,
and from $256\times256\times128$ via $512\times512\times128$ to $1408\times1156\times128$ on LLFF.
The prefix uses $\lambda_R=0.15$, $\lambda_S=0.05$, and $\lambda_\chi=0.5$.
The weight $\lambda_{\mathrm{res}}$ stays at $1$ until the final upsampling and decays linearly to $0.1$ by the end of the prefix.
Surface voxels satisfy $\sigma_v>0.1$ and $Q_v>10^{-2}$.
Local priors use $\kappa=15$ and $p=0.8$ and act on a random 1\% subset of surface voxels per iteration.
The dark-neutral prior applies to voxels whose mean observed color has a channel mean of at most $0.15$ and a chromaticity spread of at most $0.04$,
with a target reflectance of $0.05$ per channel.
Each KDE feature bandwidth follows Scott's rule,
$H_d=s_d n_{\mathrm{eff}}^{-1/7}$,
where $d$ indexes the three features, $s_d$ is $1.4826$ times the confidence-weighted median absolute deviation of feature $d$ over surface voxels,
and $n_{\mathrm{eff}}$ is the effective number of surface voxels under the confidence weights.
The 3D KDE histogram has 128 to 384 bins per axis,
valley merge uses $\tau=0.7$,
and regions with less than 0.1\% of the total confidence merge into adjacent regions.
Boundary calibration weights each cross-material voxel pair $(u,v)$ by $\min(Q_u,Q_v)$ to compute the weighted median $\Delta_{mn}$ and the normalized pair weight $\omega_{mn}$,
which sums to $1$ over active pairs with at least 20 boundary edges.
We set $\lambda_g=10^{-3}$ and propagate shifts to unlabeled voxels through eight rounds of neighbor averaging.
On LLFF, training rays are composited over random RGB backgrounds,
the dark-neutral prior is disabled,
and total-variation priors act on $\boldsymbol{\rho}_v$ and $\ell_v$ (weight $5\times10^{-3}$) and on $\mathbf{h}_{v,b}$ (weight $1.5\times10^{-2}$) during the prefix and fitting stages.

\textit{Ablation variants.}
\emph{w/o residual} renders $\mathbf R S$ alone and skips residual refinement.
The view-independent residual share is the mean of $|Y_0 \mathbf{h}_{v,0}|$ across surface voxels and channels, divided by mean reflectance.
Setting $\lambda_R=\lambda_S=\lambda_\chi=0$ removes all local and dark-neutral priors (\emph{w/o local priors}).
\emph{w/ ray-level priors} applies $\mathcal{L}_R$ and $\mathcal{L}_S$ to adjacent pixels of rendered $8\times8$ patches using the observed chromaticities of the pixels and keeps $\mathcal{L}_\chi$ on the voxels.
\emph{w/ priors in fitting} keeps local priors active until KDE extraction under the same total iterations (Fig.~\ref{fig:supp_lego}(a)).
\emph{w/o valley threshold} sets $\tau=0$,
and \emph{w/o alignment} skips alignment but keeps KDE labels for calibration.
Both share the prefix checkpoint with \emph{Ours (prefix)} and the subsequent fitting checkpoint with \emph{Ours (full)}.
In the calibration ablation, \emph{Full w/o calibration} applies neither shift,
\emph{Prefix + $c$} and \emph{Full + $c$} solve $c$ on the uncalibrated shading of the respective model,
and \emph{Full + $g_m$} sets $c=0$.
The conference baseline is trained to $512^3$ under its original settings.
Figure~\ref{fig:supp_ablation} shows these variants on Chair,
and Fig.~\ref{fig:supp_lego}(b) and Table~\ref{tab:supp_meanshift_sweep} compare mean shift with our KDE.

\section{Additional Results}
Tables~\ref{tab:supp_objects_refl} and~\ref{tab:supp_nvs} report per-scene reflectance, novel view synthesis, and training time.
Figure~\ref{fig:supp_materials} shows extracted materials and regions, and Fig.~\ref{fig:supp_llff_decomp} shows LLFF decompositions.
Table~\ref{tab:supp_calibration} reports per-scene PSNR for the calibration ablation (\emph{Raw}) and the brightness rule (\emph{Rule}),
and Table~\ref{tab:supp_quantile} varies the shading quantile that sets $c$.
\begin{figure*}[!t]
	\centering
	\includegraphics[width=\textwidth]{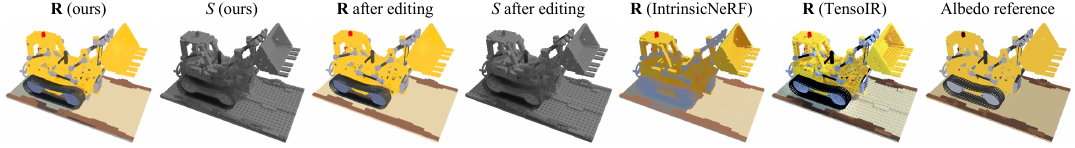}
	\caption{Lego trained on the original NeRF-Synthetic images with a sharp cast shadow on the baseplate.
			 From left: reflectance (R) and shading (S) of IntrinsicGrid, R and S after a single region edit on the shadowed baseplate,
			 raw reflectance of IntrinsicNeRF and TensoIR, and the albedo reference.}
	\label{fig:supp_shadow}
\end{figure*}
\begin{table}[!t]
\centering
\caption{Reflectance PSNR for other shading quantiles of the calibration (means over scenes). Corr. is the corrected PSNR. All other results use 0.75.}
\label{tab:supp_quantile}
\fontsize{7.5}{9}\selectfont
\setlength{\tabcolsep}{4pt}
\begin{tabular}{l*{4}{c}}
\toprule
& \multicolumn{2}{c}{NeRF-Synthetic} & \multicolumn{2}{c}{Synthetic4Relight}\\
\cmidrule(lr){2-3}\cmidrule(lr){4-5}
Quantile & Raw & Corr. & Raw & Corr.\\
\midrule
0.50 & 23.16 & 27.02 & 24.38 & 27.76 \\
0.60 & 23.54 & 27.01 & 24.95 & 27.77 \\
0.70 & 23.54 & 27.01 & 25.30 & 27.78 \\
0.75 & 23.39 & 27.00 & 25.37 & 27.78 \\
0.80 & 23.01 & 26.95 & 25.35 & 27.78 \\
0.90 & 21.47 & 26.79 & 24.93 & 27.79 \\
0.95 & 20.14 & 26.48 & 24.17 & 27.80 \\
\bottomrule
\end{tabular}
\end{table}

\begin{figure}[!t]
	\centering
	\includegraphics[width=0.9\linewidth]{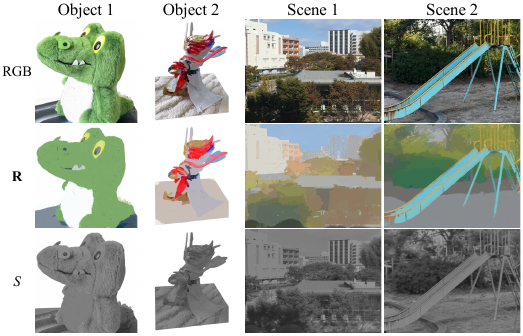}
	\caption{IntrinsicGrid on our iPhone 15 Pro captures. Rows show a held-out view (RGB), reflectance (R), and shading (S).}
	\label{fig:supp_captures}
\end{figure}

\textit{Strong cast shadows.}
Figure~\ref{fig:supp_shadow} evaluates Lego from the original NeRF-Synthetic dataset,
where directional lighting casts a sharp shadow with a subtle bluish ambient shift onto the baseplate.
IntrinsicGrid, IntrinsicNeRF, and TensoIR all keep this shadow in their estimates.
IntrinsicGrid isolates this shadowed area as one region (Section~\ref{sec:discussion}),
and correcting its reflectance to the lit baseplate color moves the shadow into shading.

\textit{Our captures.}
We recorded two tabletop objects and two outdoor forward-facing scenes on an iPhone 15 Pro with locked exposure and white balance,
using camera poses from COLMAP and object masks from SAM~2.
Object and scene runs use the NeRF-Synthetic and LLFF hyperparameters, respectively.
As shown in Fig.~\ref{fig:supp_captures} on held-out views,
IntrinsicGrid separates surface reflectance from self-occlusion and foliage shading under natural illumination.

\section{Editing Operations}
Recoloring either assigns one target color to all selected voxels or scales the target color at each voxel by the ratio of its reflectance channel mean to the selection mean.
Both modes convert the residual of selected voxels to grayscale and keep its directional intensity.
Shading edits scale or set the scalar shading field and keep the view-dependent residual unchanged.
Image mapping projects the center of each selected voxel into a chosen view, bilinearly samples the source image,
scales the sampled color to match the mean brightness of the selection, and converts the residual to grayscale as in recoloring.
\end{document}